%% file: main.tex
\documentclass{article}

\usepackage[preprint]{neurips_2026}

\usepackage[utf8]{inputenc}
\usepackage[T1]{fontenc}

\usepackage{textcomp}
\usepackage{hyperref}
\usepackage{url}
\usepackage{booktabs}
\usepackage{tabularx}
\usepackage{amsfonts,amsmath,amssymb}
\usepackage{microtype}
\usepackage{xcolor}
\usepackage{graphicx}
\usepackage{multirow}
\usepackage{enumitem}
\usepackage{caption}
\definecolor{linkslate}{HTML}{2B4A63}
\hypersetup{colorlinks=true,linkcolor=linkslate,citecolor=linkslate,urlcolor=linkslate}

\def\cinum#1{\cinumaux#1\relax}
\def\cinumaux#1#2\relax{\ifx-#1\textminus#2\else#1#2\fi}
\newcommand{\ci}[2]{\,\mbox{[\cinum{#1},\,\cinum{#2}]}}
\newcommand{\vci}[3]{\begin{tabular}[t]{@{}c@{}}$#1$\\[-1pt]{\scriptsize[\cinum{#2},\,\cinum{#3}]}\end{tabular}}
\newcommand{\mapt}{AP@0.3}
\newcommand{\stackcell}[3][c]{\begin{tabular}[#1]{@{}l@{}}#2\\#3\end{tabular}}
\newcommand{\stackhead}[2]{\begin{tabular}[b]{@{}c@{}}#1\\#2\end{tabular}}

\title{When Do Tools Help? Post-Training a 4B Vision-Language Agent\\for Brain MRI Lesion Localisation}

\author{%
  Liam Chalcroft\\
  University College London\\
  \texttt{liam.chalcroft.20@ucl.ac.uk}
}

\begin{document}

\maketitle

\begin{abstract}
Reinforcement learning (RL) can improve vision-language models (VLMs) that use visual tools, but a gain measured with
tools available need not come from the tools. We study brain MRI lesion localisation: a 4B VLM reads one 2D slice, may
run Python on its pixels for up to seven turns, and then answers with boxes and confidences. On the external NOVA benchmark,
the tool benefit (AP@0.3 with minus without tools) rises from 2.5 points after supervised fine-tuning to 11.0 after RL
in the principal run, and replacing tool outputs with a fixed placeholder or digit-resampled shams costs the RL
checkpoint 3.2 and 4.2 points more than the supervised one. Two replicate RL runs raise the tool benefit less (by 0.9
and 3.2 points), through changes in both modes, and show no added dependence on returned outputs; averaged over the
three runs, that added dependence is indistinguishable from zero. In single runs, answer-turn privileged
self-distillation curtailed search and reversed the tool benefit, and crediting search turns by their support for the
agent's own answer raised false positives and lowered AP. A supervised detector localises far better in distribution,
and MedGemma~2 26B-A4B, prompted in its native box convention, is stronger on NOVA under a post hoc answer reader. We
release code, data, weights and trajectories.
\end{abstract}

\section{Introduction}
\label{sec:intro}

RL has trained VLMs to call visual tools, such as crops, zooms or Python on the image, with gains on fine-grained
perception~\citep{zheng2025deepeyes,hong2026deepeyesv2,su2025pixelreasoner,wu2026vtoolr1,guo2025codevision}. Such
gains do not by themselves show that the tools contributed. For crop-and-zoom RL, \citet{ma2026med} find that
improvements are dominated by intrinsic learning, and \citet{guo2026withtools} show that tool availability, the call
format and the information tools return can have different effects. Whether a policy learns to use tool outputs as
evidence is an empirical question.

\begin{figure}[t]
  \centering
  \includegraphics[width=\linewidth]{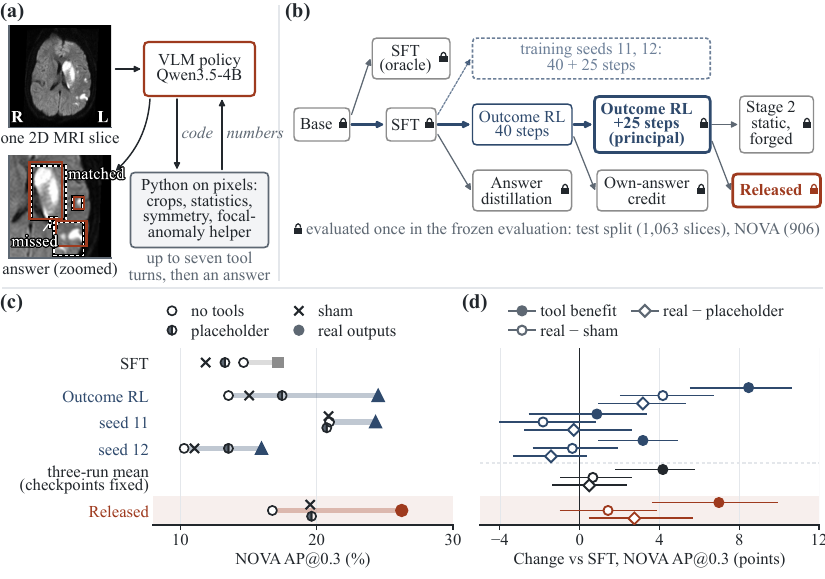}
  \caption{\textbf{Task, training and headline result.} (a) The agent reads one 2D MRI slice (radiological
  orientation; R marks the patient's right), writes Python that runs on the pixel array and reads back numbers, for up to
  seven turns, then answers with boxes and confidences. The zoomed answer, on the test-split slice of
  Appendix Figure~\ref{fig:gallery}b, shows the released checkpoint's boxes (solid) against the reference boxes (dashed): three
  lesions are matched and one is missed. (b) Training lineage. Answer distillation replaces the first 40-step outcome-RL
  phase, own-answer credit the second 25-step phase, and stage~2 adds 25 steps to outcome RL; the dashed box is
  outcome RL repeated at training seeds 11 and 12. Padlocks mark the nine models of the frozen evaluation
  (Table~\ref{tab:main}). (c) NOVA \mapt\ of the same checkpoint without tools, with tool outputs replaced by a
  placeholder or a digit-resampled sham, and with real outputs. (d) Change against SFT in the tool benefit and in the
  real-minus-sham and real-minus-placeholder margins, with case-clustered 95\% intervals; the three-run mean holds the
  checkpoints fixed.}
  \label{fig:overview}
\end{figure}

Brain MRI lesion localisation makes this testable. Numerical access to the pixel array is a potential route to intensity
and asymmetry information that visual tokens may not preserve. Predicted boxes are matched to reference annotations, so
one answer can contain both correct and false findings. We post-train Qwen3.5-4B~\citep{qwen35_2026} with
the Halo framework~\citep{halo2026} as an agent that reads one slice, runs Python on the array for up to seven turns
(Figure~\ref{fig:overview}) and answers with boxes and confidences. Supervised fine-tuning (SFT) on teacher trajectories
is followed by RL on an outcome-dominated reward with no learned judge (\emph{outcome RL}). We score with \mapt\ and call
the difference between one checkpoint with and without tools its \emph{tool benefit}. We ask three questions.

\textbf{(i)~Does outcome RL raise the tool benefit?} On the external NOVA benchmark~\citep{bercea2025nova} it can, but
how differed across runs: the principal run raises it most, and two replicates from the same SFT checkpoint raise it
less, through different changes with and without tools.
\textbf{(ii)~Does the rise reflect dependence on returned information?} Only in the principal run: replacing tool
outputs costs that RL checkpoint more than the SFT one, but not the replicates, so the tool benefit alone is an
incomplete summary of what RL taught.
\textbf{(iii)~Can finer-grained training signals do better?} Not in our runs. Answer-turn distillation from a
privileged copy of the policy cut training tool calls from 5.8 to 1.8 per episode and reversed the tool benefit;
weighting search turns by their support for the agent's own answer raised false positives 1.6- to 1.9-fold. Follow-up
arms, which also change the dose of the original signal, suggest a mechanism for each, but none raises the tool benefit
over its control on both development and external data.
As a secondary result, a policy reward reduced flagged diagnostic statements at two seeds, with inconsistent effects on
localisation.

Our focus is what tools contribute, not absolute localisation performance; the agent is not the strongest localiser
(Section~\ref{sec:external}). Experiments use single 2D slices, one backbone, and 65 LoRA RL steps for the principal
checkpoint (90 for the released one).

\section{Related work}
\label{sec:related}

Tool use by language models ranges from self-supervised API calls~\citep{schick2023toolformer} to programs over vision
modules~\citep{suris2023vipergpt} and guided search for small image details~\citep{wu2024vstar}
(Appendix~\ref{app:related}). Our paired with- and without-tool evaluations and output-replacement controls follow
\citet{ma2026med} and \citet{guo2026withtools}; we apply them in a task where tools return numbers rather than image
crops. NOVA evaluates localisation of rare brain pathologies without training
data~\citep{bercea2025nova}. BrReMark~\citep{li2026brremark}, the closest application-level work, trains a brain MRI VLM
with region marking, synthetic pathology and RL, and reports NOVA results under a different metric
(Appendix~\ref{app:external}). MedGemma~2~\citep{sellergren2026medgemma,medgemma2_2026} is the strongest open medical VLM
we compare against. Turn-level credit for multi-turn agents can come from repeated states across
trajectories~\citep{feng2025gigpo}, from turns that raise the probability of the correct
answer~\citep{wang2026igpo,cheng2026medpact}, or from placebo-controlled observations~\citep{muksimova2026placebo}.
Self-distillation towards a copy of the policy that sees privileged
context~\citep{liu2026sdpg,hubotter2026sdpo,penaloza2026pidistill} can fail in multi-turn
agents~\citep{su2026psp,liu2026hint}; we test whether restricting the teacher to the answer turn avoids the failure.
Penalising behaviour a monitor flags can teach evasion~\citep{baker2025obfuscation,ward2026graft,hu2026graftblog}, so we
add a separate lexical audit.

\section{Setup}
\label{sec:setup}

\subsection{Task, data and environment}
\label{sec:env}

The input is one MRI slice resampled to $480\times480$ pixels (axial in training; NOVA mixes planes); the output is a
JSON object whose box list holds at most ten boxes $[x_1,y_1,x_2,y_2]$, each with a confidence in $[0,1]$; an empty list
reports no lesion. In tools mode the model may, in each of up to seven turns before answering, write a Python cell that
runs on the slice as a float array with a NumPy subset and six helpers: crop statistics, a left-right comparison against
the mirrored region, thresholded connected regions, intensity windows, line profiles, and a focal-anomaly helper that
ranks blocks by contrast against a surrounding ring and against the mirrored block. In direct mode the model answers in
one turn, from the same prompt minus the tool description. Cells run unprivileged, with no network and no access to
labels, and only regions that the runner logs as read count as inspected (Appendix~\ref{app:env}).

The in-distribution data come from seven public cohorts: MSD brain tumour~\citep{antonelli2022msd}
(derived from BraTS~\citep{menze2015brats,bakas2017brats}), ISLES 2022~\citep{hernandezpetzsche2022isles},
MSLesSeg~\citep{guarnera2025mslesseg}, ReMIND~\citep{juvekar2024remind}, SOOP~\citep{absher2024soop},
ARC~\citep{gibson2024arc} and healthy IXI scans~\citep{ixi_dataset}, with lesion-free slices balanced so that skull
presence does not predict lesion presence. Boxes enclose connected components of the segmentation masks
(Appendix~\ref{app:data}). Slices are split by case identifier into 4,351 training, 645 development and 1,063 test slices
(285 patients, 1,248 gold boxes, 232 lesion-free slices of which 126 are IXI); model selection used a fixed 300-slice
development subset (dev300). An audit after the test runs found 27 test patients also in training under a second MSD
case identifier; every test result excludes them (Appendix~\ref{app:overlap}). NOVA~\citep{bercea2025nova} has 906 slices
from 281 cases with 1,068 expert-drawn boxes, no lesion-free slices, and about a quarter non-axial slices. It was never
used for training or initial checkpoint selection; pretraining exposure of the base model or teachers cannot be excluded.

\subsection{Training objective and protocol}
\label{sec:reward}
\label{sec:training}

Predicted boxes $P$ are matched one-to-one to gold boxes $G$ by the Hungarian algorithm~\citep{kuhn1955hungarian}
maximising total IoU, and pairs with IoU $<0.1$ are dropped, leaving matches $M$. A prediction $p_i$ matched to $g_j$
earns
\begin{equation}
  q_i=\mathrm{IoU}(p_i,g_j)\,\min\Bigl\{1,\;\frac{2\,\mathrm{area}(g_j)}{\mathrm{area}(p_i)}\Bigr\},
\end{equation}
which penalises oversized boxes, and an unmatched one earns $q_i=0$. With confidences $c_i$, the outcome and its
confidence-penalised form~\citep{brier1950} are
\begin{equation}
  O=\frac{\sum_i q_i}{|G|+|P|-|M|},\qquad
  O_\text{cal}=\max\Bigl(0,\;O-\frac{0.15}{|P|}\sum_i(c_i-q_i)^2\Bigr),
\end{equation}
with $O_\text{cal}=O$ for an empty answer; the penalty targets localisation quality rather than a binary event. A correct
empty answer on a lesion-free slice has $O=1$ if both hemispheres were inspected and $O=0$ otherwise. With $E$ the
fraction of gold boxes both matched and covered by a lesion-scale region that an earlier cell read, the reward is
\begin{equation}
  R=0.98\,O_\text{cal}+0.02\,E,
\end{equation}
and malformed, truncated and unanswered episodes score 0 (Appendix~\ref{app:reward}). The inspection requirement and $E$
reward tool use directly, so we ask whether tools help after RL, not whether RL discovers them.

All RL runs train a rank-32 LoRA adapter~\citep{hu2022lora} on the language model, with the vision tower frozen, on the
4,351 training slices (conditions and implementation in Appendix~\ref{app:conditions}). Advantages are mean-normalised as
in MaxRL~\citep{tajwar2026maxrl}, $A_i=(r_i-\bar r)/\bar r$ over groups of four rollouts ($A_i=0$ when $\bar r=0$).
Because this normalisation is scale-free, a small reward term can set the advantage when the outcome is constant within
a group, so ``outcome-dominated'' describes the reward, not every gradient. The loss is a token-level policy gradient
with an importance correction for one-step-stale rollouts and no KL penalty; training uses learning rate
$2\times10^{-5}$, four slices per step and temperature 1.0.
\textbf{SFT:} two open-weight teachers, GLM-5.3-Flash~\citep{glm5team2026glm5} and Qwen3.8-27B~\citep{qwen38}, solved
training slices with the same tools and no labels; 552 trajectories passed our filter. \textbf{SFT (oracle)} adds
scripted demonstrations from a planner that sees the gold boxes.
\textbf{Outcome RL} trains 40 steps from SFT, merges the adapter, and trains a fresh adapter for 25 more steps. The
principal run used training seeds 1 and 2 on RTX Pro 6000 GPUs; two replicates, labelled seed 11 and seed 12 by their
first-phase seeds, repeat both phases on H100 GPUs. The two \textbf{finer-grained training signals}
(Section~\ref{sec:failures}) replace the first 40 steps (answer distillation) or the last 25 (own-answer credit).
\textbf{Stage~2} continues outcome RL for 25 steps on real slices plus synthetic lesions on healthy IXI
slices~\citep{ixi_dataset}, drawn uniformly (static) or from a fitted lesion-type curriculum (forged; it did not beat
uniform sampling, Appendix~\ref{app:forger}). The \textbf{released checkpoint}, a supplementary system rather than the
reference for the tool analyses, is the forged arm with the policy reward of Section~\ref{sec:wc} at continuation
seed~3, chosen on development data before the test split was opened.

\subsection{Evaluation and tool-output interventions}
\label{sec:eval}

The headline metric is \mapt: single-class COCO-style~\citep{lin2014coco} average precision at IoU 0.3 over
predictions pooled across images, with confidence-ordered one-to-one matching. Because AP need not penalise low-ranked
extra boxes, we report false positives (FP) at IoU 0.3 per 100 slices beside it; recall is the share of gold boxes
matched, and an episode without a valid answer contributes no boxes. Published NOVA numbers use other metric
definitions (Appendix~\ref{app:external}).

Four estimands compare NOVA \mapt\ on the same images and sampling seeds. A checkpoint's \emph{tool benefit} is its
score with tools minus without, and the \emph{interaction} is an RL checkpoint's tool benefit minus SFT's. Two controls
replace each tool output during the episode, after the cell has run: a \emph{sham} of the same format with resampled
digits, or a fixed \emph{placeholder}. A \emph{replacement margin} is a checkpoint's score with real outputs minus with
replaced ones, and a \emph{replacement interaction} is an RL checkpoint's margin minus SFT's. Within a checkpoint, real
minus placeholder holds the protocol, turns and token budget fixed, so it is the most direct test of whether returned
information is used. A rescue (harm) is an image and sampling seed with a box at IoU $\ge0.3$ with tools but not
without (or the reverse). Differences are computed before rounding.

\subsection{Statistical protocol}
\label{sec:stats}

The nine models in Table~\ref{tab:main} were frozen before the test split was opened and evaluated once under a fixed
protocol of three sampling seeds, sampling parameters and token budgets (the \emph{frozen evaluation};
Appendix~\ref{app:seals}). Everything else (tool-output controls, replicates, follow-up arms, external references) was
designed afterwards, is exploratory, and does not use the test split unless stated. Intervals are 95\% percentile
intervals from 2,000 bootstrap resamples~\citep{rutter2000clustered}, clustered by patient on internal data and by case
on NOVA (Appendix~\ref{app:bootstrap}), with the three sampling seeds averaged in every draw. They cover patients (or
cases) for fixed checkpoints, not variation between training runs, which can change conclusions when runs are
few~\citep{bouthillier2021variance,agarwal2021precipice}. Outcome RL was trained three times and the two forged stage-2
arms at two continuation seeds; every other condition was trained once.

\section{When does outcome RL improve tool use?}
\label{sec:tools}

\begin{table}[t]
  \centering
  \caption{\textbf{Main results} of the nine models of the frozen evaluation. Test \mapt\ (\%) with patient-clustered
  95\% intervals; FP per 100 test slices; IXI: share of 126 lesion-free IXI test slices given any box; calls: tool calls
  per test episode; NOVA \mapt\ with tools. Means over three sampling seeds. Scores without tools are in
  Tables~\ref{tab:benefit} and~\ref{tab:mitigations} and Appendix Figure~\ref{fig:main}.}
  \label{tab:main}
  \small
  \setlength{\tabcolsep}{4pt}
  \begin{tabular}{@{}lrlrrrr@{}}
    \toprule
    & \multicolumn{5}{c}{Test, with tools} & NOVA \\
    \cmidrule(lr){2-6}\cmidrule(l){7-7}
    Condition & \multicolumn{2}{c}{\mapt\ $\uparrow$} & FP $\downarrow$ & IXI (\%) $\downarrow$ & Calls & \mapt\ $\uparrow$ \\
    \midrule
    Base & 0.20 & {\footnotesize\ci{0.0}{0.6}} & 10.1 & 4.8 & 7.78 & 0.02 \\
    SFT & 23.47 & {\footnotesize\ci{19.8}{27.3}} & 94.1 & 32.0 & 7.00 & 17.15 \\
    SFT (oracle) & 24.31 & {\footnotesize\ci{20.6}{28.4}} & 90.0 & 20.1 & 7.13 & 16.15 \\
    \midrule
    Outcome RL & 33.05 & {\footnotesize\ci{27.7}{38.3}} & 30.8 & 10.1 & 5.68 & 24.52 \\
    \midrule
    Answer distillation & 18.71 & {\footnotesize\ci{15.1}{22.0}} & 79.9 & 29.6 & 1.50 & 16.84 \\
    Own-answer credit & 27.22 & {\footnotesize\ci{23.1}{31.8}} & 56.7 & 19.8 & 5.94 & 17.82 \\
    \midrule
    Stage 2 (static) & 31.99 & {\footnotesize\ci{26.4}{36.9}} & 31.1 & 15.6 & 5.89 & 27.55 \\
    Stage 2 (forged) & 27.96 & {\footnotesize\ci{23.3}{32.5}} & 27.3 & 11.4 & 6.32 & 20.57 \\
    Released & 30.90 & {\footnotesize\ci{25.2}{35.9}} & 29.0 & 8.7 & 5.26 & 26.24 \\
    \bottomrule
  \end{tabular}
\end{table}

\begin{table}[t]
  \centering
  \caption{\textbf{Tool benefit and tool-output controls on NOVA} (\mapt, means over three sampling seeds; case-clustered
  95\% intervals for fixed checkpoints, bootstrap drawn jointly over the compared runs). Interaction: tool benefit minus
  SFT's. Real $-$ placeholder and real $-$ sham: replacement margins. $\Delta$FP: false positives per 100 slices with
  minus without tools. Net: rescues minus harms per 100 image-seed pairs. Mean (SD) is over the three outcome-RL runs,
  which share the SFT checkpoint.}
  \label{tab:benefit}
  \label{tab:seeds}
  \footnotesize
  \setlength{\tabcolsep}{2.2pt}
  \begin{tabular}{@{}lrrcccccc@{}}
    \toprule
    Run & Tools & Direct & \stackhead{Tool}{benefit} & \stackhead{Interaction}{vs SFT} & \stackhead{Real $-$}{placeholder}
      & \stackhead{Real $-$}{sham} & \stackhead{$\Delta$FP}{per 100} & \stackhead{Net}{per 100} \\
    \midrule
    SFT & 17.15 & 14.64 & \vci{+2.51}{+0.6}{+5.3} & & \vci{+3.87}{+1.8}{+6.0} & \vci{+5.29}{+3.4}{+7.1}
      & \vci{+22.3}{+16.8}{+28.0} & \vci{-0.8}{-2.9}{+1.4} \\
    \midrule
    Outcome RL, principal & 24.52 & 13.53 & \vci{+10.98}{+8.3}{+13.8} & \vci{+8.47}{+5.5}{+10.7}
      & \vci{+7.05}{+4.9}{+9.2} & \vci{+9.46}{+7.2}{+12.1} & \vci{-13.1}{-16.6}{-9.7} & \vci{+8.1}{+5.9}{+10.6} \\
    Outcome RL, seed 11 & 24.32 & 20.95 & \vci{+3.37}{+0.8}{+5.6} & \vci{+0.86}{-2.6}{+3.4} & \vci{+3.58}{+1.9}{+5.7}
      & \vci{+3.45}{+1.6}{+5.6} & \vci{+0.1}{-3.3}{+3.4} & \vci{+2.2}{-0.1}{+4.3} \\
    Outcome RL, seed 12 & 15.96 & 10.28 & \vci{+5.68}{+3.9}{+7.9} & \vci{+3.17}{+0.9}{+4.9} & \vci{+2.43}{+0.6}{+4.2}
      & \vci{+4.92}{+2.9}{+7.2} & \vci{-13.9}{-18.5}{-9.6} & \vci{+3.4}{+1.2}{+5.5} \\
    Mean (SD) & 21.60 & 14.92 & $+6.68$ (3.90) & $+4.17$ (3.90) & $+4.35$ (2.41) & $+5.94$ (3.13) & & \\
    \midrule
    Released & 26.24 & 16.75 & \vci{+9.49}{+6.7}{+12.8} & \vci{+6.98}{+3.6}{+9.9} & \vci{+6.61}{+4.7}{+9.3}
      & \vci{+6.71}{+4.3}{+9.3} & \vci{-8.9}{-12.6}{-5.5} & \vci{+7.2}{+4.7}{+9.9} \\
    \bottomrule
  \end{tabular}
\end{table}

\subsection{Tool benefit across training runs}
\label{sec:benefit}

\paragraph{Principal run.} After SFT, tools raise NOVA \mapt\ by 2.5 points but rescue and harm about as many images and
add 22 false positives per 100 slices (Table~\ref{tab:benefit}). After outcome RL, tools raise \mapt\ by 11.0 points, net
8.1 rescues per 100 image-seed pairs, and remove 13 false positives per 100 slices, while direct mode does not improve
(13.53 against 14.64). The interaction of 8.47\ci{5.52}{10.65} points does not isolate the returned numbers from tool
instructions, extra turns and a larger token budget (8,192 against 3,072 tokens); on the 350 slices where no direct
episode of any run reached the cap, it is 12.21\ci{7.07}{17.01} (post hoc).

\paragraph{Replicates.} Two replicates repeat both phases of outcome RL from the same SFT checkpoint. The interaction is
positive in every run (mean 4.17, SD 3.90), but the replicates reach it differently. Seed 11 improves in both modes, as
intrinsic learning would, and its interval includes zero; seed 12 declines in both modes, its interaction (interval
excluding zero) coming from a larger fall without tools. Because RL trains in tools mode only, direct mode is off the
training distribution and can drift, so a positive interaction does not by itself require better use of tools. A joint
bootstrap gives \ci{1.77}{5.80} for the mean interaction with the three checkpoints held fixed; a random-effects
standard error that includes training-run variation is 2.41 points, and three runs are too few for an interval over
runs. At IoU 0.5 the interaction remains for the principal run (4.00\ci{2.36}{5.45}) but not for the replicates (0.28
and 0.75). The replicates ran on different GPUs, confounding seed with hardware; after 40 steps the three runs score
19.73, 20.30 and 16.65 with tools, so most of the gap opened in the second phase, by whose end the replicates inspect 5
to 8 focal regions per episode against 15 (Appendix~\ref{app:evidence}).

\subsection{Dependence on returned information}
\label{sec:info}

Following \citet{guo2026withtools}, we re-ran frozen checkpoints on NOVA with each tool output replaced by a sham or a
placeholder (Table~\ref{tab:benefit}, Figure~\ref{fig:overview}c--d); unlike their edits of finished trajectories, the
replacement happens during the episode, so later turns respond to it. In the principal run, real outputs beat the sham
by 9.46 points and the placeholder by 7.05, against 5.29 and 3.87 after SFT: RL added 4.17\ci{2.02}{6.73} points to the
real-minus-sham margin and 3.17\ci{0.94}{5.35} to the real-minus-placeholder margin, consistent with increased
dependence on returned information. Real outputs beat the sham in every RL run, but in the replicates neither margin
exceeds SFT's (sham interactions $-1.84$\ci{-4.04}{+0.84} and $-0.37$\ci{-2.36}{+1.92}), so the added dependence is
specific to the principal run; averaged over the three runs, RL adds $+0.66$\ci{-0.98}{+2.63} to the real-minus-sham
margin and $+0.48$\ci{-1.37}{+2.36} to the real-minus-placeholder margin. A smaller benefit persists without observation
content: with the placeholder, outcome RL and the released checkpoint still beat their direct mode by 3.9 and 2.9
points, pointing to the multi-turn protocol or extra inference computation. After RL the sham scores below the
placeholder ($-2.41$\ci{-4.14}{-0.97}), so real minus sham mixes lost information with misleading input.

Two further analyses are consistent with use of tool evidence after RL, though not with faithful use. With every
confidence set equal, outcome RL keeps 7.66\ci{5.51}{10.10} of its 10.98-point tool benefit (SFT's reverses, $-2.45$;
Appendix Table~\ref{tab:conffree}), so tools change which boxes are reported, not only their ranking. And of the
lesions that tools rescued and the frozen helper-only detector misses, 96.5\%\ci{93.8}{98.9} were inspected at lesion
scale before the answer, although the agent sees the image first and may have recognised them before checking
(Appendix~\ref{app:evidence}).

\subsection{Localisation performance and operating points}
\label{sec:mainres}

In the principal run, outcome RL improves on SFT by 9.58\ci{6.9}{12.0} \mapt\ points on the test split and
7.36\ci{5.3}{9.5} on NOVA, and cuts test false positives by two thirds (Table~\ref{tab:main}). The released checkpoint
improves on SFT by 7.43\ci{4.1}{10.0} test points and 9.09\ci{6.5}{11.7} on NOVA, and gives a box on the fewest
lesion-free IXI slices of any trained model (8.7\%, against 32.0\% for SFT). Outcome RL scores 2.15\ci{0.6}{4.2} points
higher on test; the released checkpoint was chosen on dev300 for its lower rate of unrequested diagnoses and
localisation comparable to the other stage-2 arms (Appendix Table~\ref{tab:dev300}). Oracle demonstrations in SFT
lowered IXI false alarms (20.1\% against 32.0\%) without a clear change in \mapt. The base model rarely answers within
eight turns in tools mode (3.2\% of test episodes). At 0.1 false positives per image on NOVA, tools raise outcome RL's
lesion sensitivity from 2.7\% to 20.2\% (difference 17.4\ci{14.5}{20.6} points); in recall by lesion size, the gain is
detectable for mid-sized and large lesions but not for the 26 small NOVA boxes (Appendix Table~\ref{tab:sizes}).

\section{When finer-grained training signals undermine tool use}
\label{sec:failures}

Answer distillation and own-answer credit add finer-grained signals to outcome RL. Each is matched to its
control in parent, seed, data and steps; own-answer credit redistributes existing positive advantage across turns
rather than adding reward information. Each has two exploratory follow-up arms (Table~\ref{tab:mitigations}) that
change one setting but also how often the original signal applies. Every arm was trained once, so the mechanisms below
are exploratory.

\begin{table}[t]
  \centering
  \caption{\textbf{Finer-grained training signals and follow-up arms} (NOVA, one training run each). Upper block: 40
  steps from SFT; lower block: 25 steps from the 40-step outcome-RL checkpoint. Indented follow-up arms ran on H100, the
  rest on RTX Pro 6000. Tools, direct: \mapt\ with and without tools; FP: false positives per 100 slices with tools;
  calls: tool calls per episode.}
  \label{tab:mitigations}
  \small
  \setlength{\tabcolsep}{4pt}
  \begin{tabular}{@{}lcccrr@{}}
    \toprule
    Arm & Tools & Direct & Tool benefit & FP & Calls \\
    \midrule
    Outcome RL, 40 steps (control) & 19.73 & 15.59 & $+4.14$\ci{+1.53}{+6.47} & 33 & 5.7 \\
    Answer distillation & 16.84 & 19.63 & $-2.79$\ci{-4.58}{-0.22} & 66 & 1.5 \\
    \quad hints only when lesions remain & 24.81 & 14.12 & $+10.68$\ci{+8.41}{+13.72} & 99 & 5.6 \\
    \quad hint in sampling, not in the loss & 18.09 & 13.35 & $+4.75$\ci{+2.63}{+7.53} & 54 & 4.8 \\
    \midrule
    Outcome RL, 65 steps (control) & 24.52 & 13.53 & $+10.98$\ci{+8.32}{+13.75} & 28 & 5.6 \\
    Own-answer credit & 17.82 & 16.40 & $+1.43$\ci{-1.39}{+3.98} & 52 & 5.9 \\
    \quad verified-finding credit & 21.05 & 16.72 & $+4.33$\ci{+1.83}{+6.82} & 36 & 4.3 \\
    \quad shuffled own-answer credit & 21.60 & 15.49 & $+6.11$\ci{+3.91}{+8.67} & 26 & 6.6 \\
    \bottomrule
  \end{tabular}
\end{table}

\begin{figure}[t]
  \centering
  \includegraphics[width=\linewidth]{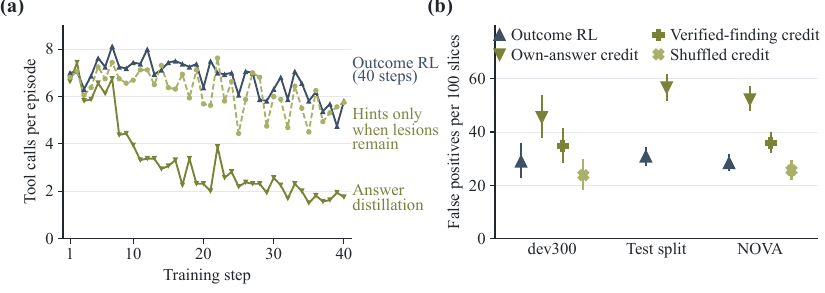}
  \caption{\textbf{Finer-grained training signals and follow-up arms} (one training run each). (a) Mean tool calls per
  training episode over the first 40 RL steps: search collapses under answer distillation but not with hints only when
  lesions remain (hint in sampling is omitted). (b) False positives at IoU 0.3 per 100 slices after 65 steps; the follow-up arms were
  evaluated on dev300 and NOVA. Error bars are 95\% intervals clustered by patient or case.}
  \label{fig:failures}
\end{figure}

\paragraph{Answer distillation shortened search.} Answer distillation adds a full-vocabulary reverse-KL term from the
policy to a stop-gradient copy of itself shown privileged information on the answer turn only, with weight 0.15 for 32
steps, then decayed to zero. Unlike self-distilled policy gradient (SDPG;~\citealp{liu2026sdpg}), it applies at either
advantage sign and without a reference KL. The teacher sees the gold boxes of lesions that earlier calls covered (with a
note if another lesion remains), a negative confirmation once both hemispheres of a lesion-free slice were inspected, or
nothing. Search collapsed after step 7 (Figure~\ref{fig:failures}a): from the first to the last ten steps, tool calls
fell from 5.8 to 1.8 per episode and inspected focal regions from 13.0 to 1.2, against 7.2 to 6.0 calls for matched
outcome RL. The checkpoint is 4.76\ci{3.0}{7.2} points below SFT on test (its control was evaluated on dev300 and NOVA
only), and on NOVA it scores lower with tools than without ($-2.79$\ci{-4.58}{-0.22}), through both lower tools-mode
\mapt\ (16.84 against 19.73 for its control) and higher direct-mode \mapt\ (19.63 against 15.59, the best direct score
among the frozen-evaluation models). Complete-evidence confirmations rose from 7.0\% to 13.7\% of assistant turns, while
the partial-evidence note appeared on at most 2.5\%. We hypothesise that distilling towards a teacher told that the
evidence is complete sharpens the decision to answer and, through shared parameters, generalises to answering earlier;
alternatively, the restriction may concentrate distillation where privileged and unprivileged contexts differ
most~\citep{radevski2026opsd}. Confining the teacher to evidence-gated answer turns, unlike \citet{su2026psp} and
\citet{liu2026hint}, did not prevent the collapse.
Giving privileged context only when lesions remain uninspected (``hints only when lesions remain'') removes both
confirmation types but also cuts hinted turns from 19.6\% to 0.9\%, confounding hint content with dose. Search no
longer collapses (6.7 to 5.6 calls), and the tool benefit exceeds its control's by 6.54\ci{4.48}{9.65} on NOVA but not
on dev300 ($-1.88$\ci{-5.31}{+2.93}), while false positives per 100 slices rise from 33 to 99 on NOVA and from 28 to 132
on dev300. The arm preserved search but raised false positives, with inconsistent gains across datasets. Showing the
hint only while sampling, with no distillation term, also keeps search, with a tool benefit not detectably different
from the control's (Appendix~\ref{app:credit}).

\paragraph{Own-answer credit raised false positives.} For search turn $t$, $\Delta_t$ is how much the turn's observation
raised the per-token log-probability of the agent's final answer $y^*$, scored as a closing turn right after it,
relative to a sham observation (Appendix~\ref{app:credit}); it is a heuristic, not a causal advantage. A positive
trajectory advantage on search turn $t$ is multiplied by $w_t=\mathrm{clip}(c\,e^{\Delta_t/0.2},0.5,1.5)$, with $c$
setting the token-weighted mean weight to 1; negative advantages are unchanged. The trained policy keeps its tool use
(5.94 calls per test episode, against 5.68) and its dev300 recall (35.7\% against 36.7\%; on NOVA 24.7\% against
30.0\%), but scores 5.83\ci{3.3}{7.8} points lower on test and 6.69\ci{4.9}{8.8} lower on NOVA, with false positives per
100 slices rising from 29 to 46 on dev300, 31 to 57 on test and 28 to 52 on NOVA (Figure~\ref{fig:failures}b). A
positive-advantage episode can still contain a false box, and scoring the whole answer then credits observations that
support it. The closest precedent~\citep{khandoga2026counterfactual} helped single-number arithmetic answers but not
code, where correctness is spread across several elements, as in our multi-box answers. A step-level Spearman
correlation of 0.43 between mean $\Delta_t$ and false positives, and larger $\Delta_t$ in development episodes with a
false positive (Appendix Table~\ref{tab:probe}), are consistent with this; per token, observations support false and
true boxes about equally, so false boxes are credited as part of the answer rather than preferentially.
Scoring $\Delta_t$ only against the answer's true-positive boxes (``verified-finding credit'') removes two thirds of the
excess false positives (16.3\ci{13.1}{19.5} fewer per 100 NOVA slices), but reverts to uniform weights in the 66\% of
training episodes with no true positive, so it changes how often reweighting happens as well as what it targets.
Permuting $\Delta_t$ across an episode's search turns (``shuffled own-answer credit'') keeps the concentration of credit
approximately but breaks the link to the answer, and its false positives fall below outcome RL's
($-2.7$\ci{-5.0}{-0.4} per 100 slices). As \citet{zhou2026coverage} found, concentrating turn credit can be worse than
spreading it: all three reweighted arms lose 2.9 to 6.7 \mapt\ points and 4.9 to 9.6 points of tool benefit against
outcome RL on NOVA. Targeting the agent's own answer may add a false-positive effect that shuffling removes.

\section{Effects of a behavioural-constraint reward}
\label{sec:wc}

In stage~2 we add a reward when no White Circle~\citep{whitecircle2026} monitor policy flags the episode for an
unrequested diagnosis, an uninspected reported box or sandbox probing (Appendix~\ref{app:wc}). Against the same recipe
without it, the test-split diagnosis rate falls by 14.0\ci{11.9}{16.2} percentage points under a keyword lexicon and by
14.8\ci{11.4}{17.9} under White Circle, but the effect on NOVA \mapt\ is inconsistent ($+5.67$\ci{+3.9}{+8.0} at
continuation seed 3, $-4.92$\ci{-6.9}{-3.6} at seed 4). At seed 3, a one-sentence prompt instruction lowered the
keyword-flag rate further, at a 2.92-point cost in dev300 \mapt. Neither audit rules out monitor evasion.

\section{Comparison with simpler and external systems}
\label{sec:external}

\paragraph{Helper alone.} Used alone as a detector, configured on dev300 and frozen before test or NOVA, the
focal-anomaly helper scores 9.60 \mapt\ on test and 5.74 on NOVA, 21.30\ci{16.41}{25.27} and 20.50\ci{16.40}{24.58}
points below the released checkpoint, with comparable recall but far lower precision (Appendix~\ref{app:helper}). The
agent thus adds value over emitting every candidate; whether iterative selection beats a single pass over all candidates
was not tested.

\paragraph{Supervised detector.} A Faster R-CNN (ResNet-50-FPN) trained on the same slices and annotations scores
68.73\ci{64.31}{73.11} on test, 37.8 points above the released checkpoint. On NOVA (28.57\ci{23.87}{33.48}) its \mapt\
advantage is uncertain (agent minus detector $-2.33$\ci{-5.85}{+1.28}); at IoU 0.5 it leads by 9.20\ci{5.86}{12.47}. It
operates at 46.0\% recall and 1.77 false positives per image, against 31.8\% and 0.27 for the agent. Aggregating the
agent's boxes over its three sampling seeds raises its NOVA \mapt\ to 33.41 at three times the inference cost and about
twice the false positives (Appendix~\ref{app:fusion}).

\paragraph{External VLMs} ran on NOVA in direct mode with the frozen-evaluation prompt, sampling, seeds, per-turn token
cap and scorer, within the limits of their serving APIs (Appendix~\ref{app:vlms}); MedGemma~2 was prompted in its
native box convention, since it ignores the pixel-frame instruction. MedGemma~2 E4B scores 20.33, below our checkpoint.
MedGemma~2 26B-A4B scores 10.97 under the strict answer schema and 35.63\ci{31.03}{40.23} under a semantic answer
reader defined after the MedGemma runs and applied to every external model, 9.39\ci{5.88}{12.78} above our checkpoint
with tools; the same reader raises Nemotron~3.5 Super VL from 8.57 to 15.51.

\section{Discussion and limitations}
\label{sec:discussion}

Three points follow. First, the tool benefit alone does not identify what RL changed: it rose in all three runs, for
different reasons, and only the joint comparison of real, placeholder, sham and direct runs separated dependence on
returned information from intrinsic or direct-mode changes. Second, both finer-grained signals failed where supervision
depended on information the acting policy lacked or on an answer containing unverified findings; scoring credit against
verified findings removed most of the excess false positives but still trailed outcome RL, so this conditioning was not
sufficient on its own. Third, both results come from a few training runs of one backbone on one task and should not be
generalised beyond them.

The most serious limitation is training-run variance: the tool-specific result rests on one training lineage (the
principal run and the released checkpoint that continues it), the replicates ran on different hardware, and the controls
that would separate the remaining explanations are listed in Appendix~\ref{app:notrun}. All runs share one backbone and
SFT checkpoint. The agent reads single 2D slices and so cannot search across slices as radiologists
do~\citep{drew2013scanners}; it was trained on axial slices, but about a quarter of NOVA is not axial (axial-only
interaction 6.95\ci{4.05}{9.65} for the principal run, 3.31 averaged over the three runs; Appendix~\ref{app:nova}).
Absolute performance is limited: the released checkpoint recalls 31.8\% of NOVA lesions and on the test split finds none
under 5~mm. It is a research artefact, not for clinical use. NOVA contains no lesion-free slices, and the IXI results
quantify slice-level false alarms, not study-level specificity. A 400-item general-capability screen was not designed
to establish non-inferiority (Appendix Table~\ref{tab:capability}).

\paragraph{Reproducibility.} Weights, training data, test split, code and trajectories are
public.\footnote{Model: \url{https://huggingface.co/liamchalcroft/brainloc-qwen3.5-4b}; code and recipes:
\url{https://github.com/liamchalcroft/halo/tree/vlm-env-grpo}; trajectories:
\url{https://huggingface.co/datasets/liamchalcroft/brainloc-trajectories}; trace browser:
\url{https://huggingface.co/spaces/liamchalcroft/brainloc-demo}.} The pipeline reruns the checkpoint on one GPU against
pinned datasets and scoring code. Retraining the final stage alone from the published stage-1 checkpoint took 43
minutes on two H100 GPUs and scored NOVA \mapt\ 25.48\ci{20.6}{29.3} at sampling seed 0, against 27.42 for the
released checkpoint (24.77 to 27.42 over its three sampling seeds); the full chain has not been retrained
independently. Example trajectories are in Appendix~\ref{app:gallery}.

\paragraph{Acknowledgements.} Most compute and API costs were covered by credits from the White Circle Halo
post-training competition and its partners White Circle, Hugging Face, Modal and Nebius.

\bibliographystyle{plainnat}
\bibliography{references}

\clearpage
\appendix
\input{appendix}

\end{document}

%% file: appendix.tex
\section{Extended related work}
\label{app:related}

\paragraph{Visual tool use and its attribution.}
RL can induce interactive visual inspection: DeepEyes~\citep{zheng2025deepeyes} and DeepEyesV2~\citep{hong2026deepeyesv2}
reward tool-grounded answers, Pixel Reasoner~\citep{su2025pixelreasoner} adds a curiosity incentive for pixel-space
operations, VTool-R1~\citep{wu2026vtoolr1} and CodeVision~\citep{guo2025codevision} let the policy write Python over
the image, and GRIT~\citep{fan2025grit} trains reasoning chains that interleave text with explicit box coordinates.
Attribution studies separate intrinsic from tool-induced gains. \citet{ma2026med} separate intrinsic from tool-induced effects in
crop-and-zoom RL and find improvements dominated by intrinsic learning, with tool-use RL mainly reducing tool-induced harm
and making limited progress in tool-based correction of intrinsic failures; our tool benefit (with minus without tools)
corresponds to their net tool-induced difference, not to their gross call gain or correction rate.
\citet{guo2026withtools} separate tool availability, call format and returned information by editing already generated
trajectories. PriVE-Tools gives VLMs tool-derived crops, boxes and contours of counterfactual images and finds that this
evidence overrides language priors for some models and settings but not others~\citep{sun2026prive}.

\paragraph{Medical VLMs and radiological search.}
RL has been applied to medical visual question answering~\citep{pan2025medvlmr1,lai2026medr1}, grounding with spatial
rewards~\citep{xu2025medgroundr1} and agentic medical visual reasoning~\citep{jiang2026medvr,cheng2026medpact}; tool
outputs have also been used as interpretable intermediate features~\citep{liu2026toolbottleneck}. Radiologists' visual
search is studied as global impression, targeted scrutiny and decision~\citep{kundel1978,kundel2007}, with
characteristic search and recognition errors~\citep{berbaum1990,kim2014}; this motivates evidence acquisition but is not
a model the agent imitates.

\paragraph{Credit assignment and privileged information in multi-turn RL.}
Group-relative methods~\citep{shao2024deepseekmath,yu2025dapo,liu2025drgrpo} and MaxRL~\citep{tajwar2026maxrl}, which
scales advantages by the group's mean reward rather than its standard deviation, assign one trajectory-level advantage
to every turn. Turn-level schemes add per-turn signals~\citep{wei2025turnlevel,zhang2026casurvey}. IGPO rewards turns
that raise the policy's probability of the correct answer, combined with outcome rewards and propagated as discounted
returns~\citep{wang2026igpo}. IG-Search scores retrieved documents by how much they raise confidence in the gold answer
relative to random documents and modulates the advantages of search-query tokens~\citep{liang2026igsearch}, the closest
structural match to our real-versus-sham contrast apart from its gold target; potential-based shaping for search agents
is related~\citep{xie2026tips,tao2026trace}. MedPACT credits a medical tool call only if it improves a reference-answer
score over discrete options relative to both answering before the call and a matched control patch, and reports gains
on medical VQA~\citep{cheng2026medpact}; its verified target, discrete answers and single-answer correctness are
plausible reasons it succeeds where our own-answer variant does not. Placebo-controlled, observation-level credit has
also been proposed for visual tool use~\citep{muksimova2026placebo}.
\citet{khandoga2026counterfactual} replace each reasoning span of a completion by a fixed placeholder and weight its
tokens by the resulting drop in the probability of that completion's own answer span, the closest precedent for our
own-answer credit. Uniform dense credit can beat concentrating the same advantage on selected turns, as
matched-concentration shuffled controls show~\citep{zhou2026coverage}. Self-distillation with privileged information
trains a policy towards a copy of itself that sees extra context~\citep{liu2026sdpg,hubotter2026sdpo,penaloza2026pidistill}.
In multi-turn agents \citet{su2026psp} find that it teaches confident steps without the information behind them, in some
settings ending below the untrained base model, and \citet{liu2026hint} find that a teacher shown a complete
demonstration rewards copying its later actions, whereas compact turn-level hindsight avoids the degradation.

\section{Training: conditions, hyperparameters and implementation}
\label{app:conditions}
\label{app:reimpl}

\begin{table}[h]
  \centering
  \caption{\textbf{Conditions and run names.} Each RL condition changes one configuration setting of its parent; the
  realised exposure to a training signal can change as well (Section~\ref{sec:failures}). Steps count optimiser steps of
  four slices with four rollouts each; cumulative RL steps from SFT in parentheses. GPU: two RTX Pro 6000 (RTX) or two
  H100 per run. Run names beginning \texttt{stage1rep} or \texttt{mitig} carry the suffix
  \texttt{-qwen3.5-4b-brain-localiser}. The 40-step outcome-RL checkpoint (\texttt{off@40}) is the matched control for
  answer distillation; the 65-step checkpoint is not.}
  \label{tab:conditions}
  \footnotesize
  \setlength{\tabcolsep}{3pt}
  \begin{tabularx}{\linewidth}{@{}llll>{\raggedright\arraybackslash}X@{}}
    \toprule
    Condition, run name & Parent & \stackhead{Steps (cumulative),}{seed} & GPU & Change \\
    \midrule
    Base & & & & Qwen3.5-4B \\
    SFT, \texttt{tf SFT} & Qwen3.5-4B & 2 epochs & & 552 teacher trajectories \\
    SFT (oracle), \texttt{Oracle SFT} & Qwen3.5-4B & 2 epochs & & plus scripted demonstrations from a planner that sees
      the gold boxes \\
    \midrule
    Outcome RL, first phase, \texttt{off@40} & SFT & 40 (40), 1 & RTX & $R=0.98\,O_\text{cal}+0.02\,E$ \\
    Outcome RL, \texttt{C0@25} & \texttt{off@40} merged & 25 (65), 2 & RTX & second phase \\
    \begin{tabular}[t]{@{}l@{}}Outcome RL, seed 11,\\\quad\texttt{stage1rep-off-s11-40},\\\quad\texttt{stage1rep-c0-s21-25-from-s11}\end{tabular}
      & SFT & \stackcell[t]{40 (40), 11;}{25 (65), 21} & H100 & training seeds, GPU \\
    \begin{tabular}[t]{@{}l@{}}Outcome RL, seed 12,\\\quad\texttt{stage1rep-off-s12-40},\\\quad\texttt{stage1rep-c0-s22-25-from-s12}\end{tabular}
      & SFT & \stackcell[t]{40 (40), 12;}{25 (65), 22} & H100 & training seeds, GPU \\
    \midrule
    Answer distillation, \texttt{evidence@40} & SFT & 40 (40), 1 & RTX & plus reverse KL to the policy shown privileged
      evidence, answer turn only \\
    \stackcell[t]{Hints only when lesions remain,}{\quad\texttt{mitig-e1-evidinc-s1-40-r2}} & SFT & 40 (40), 1 & H100 &
      teacher hinted only when some but not all lesions met the gate \\
    \stackcell[t]{Hint in sampling,}{\quad\texttt{mitig-e2-hintsample-s1-40-r2}} & SFT & 40 (40), 1 & H100 & no KL term;
      evidence hint appended to tool outputs of half the slices while sampling \\
    Own-answer credit, \texttt{C1@25} & \texttt{off@40} merged & 25 (65), 2 & RTX & plus per-turn weights from
      $\Delta_t$ against the agent's own answer \\
    \stackcell[t]{Verified-finding credit,}{\quad\texttt{mitig-c2-verified-s2-25-r2}} & \texttt{off@40} merged &
      25 (65), 2 & H100 & $\Delta_t$ scored against the answer's true positives; uniform weights if none \\
    \stackcell[t]{Shuffled own-answer credit,}{\quad\texttt{mitig-c3-shuffled-s2-25}} & \texttt{off@40} merged &
      25 (65), 2 & H100 & own-answer $\Delta_t$ permuted across search turns before weighting \\
    \midrule
    \stackcell[t]{Stage 2 (static), (static + policy reward),}{\quad\texttt{S2-Static}, \texttt{S2-Static+WC}} &
      \texttt{C0@25} merged & 25 (90), 3 & H100 & real + synthetic pool, uniform lesion-type proposal; with or without
      $0.25\times$ policy reward \\
    \stackcell[t]{Stage 2 (forged), (forged + policy reward),}{\quad\texttt{S2-Forged}, \texttt{S2-Forged+WC}} &
      \texttt{C0@25} merged & \stackcell[t]{25 (90),}{seeds 3 and 4} & H100 & real + synthetic pool, fitted lesion-type
      proposal; with or without $0.25\times$ policy reward (released: with, seed 3) \\
    Stage 2 (real only), \texttt{S2-Real} & \texttt{C0@25} merged & 25 (90), 3 & H100 & real pool only \\
    \bottomrule
  \end{tabularx}
\end{table}

\paragraph{Setup.} Checkpoints are identified by the run names of Table~\ref{tab:conditions}. The outcome-RL replicates (seeds 11 and 12)\label{app:seeds} share the principal run's SFT checkpoint and configuration
but differ in training seeds and GPU type, so only the RL continuation is replicated. Each
phase trains a fresh rank-32 LoRA ($\alpha=64$) on the language model's attention, gated-delta-net and MLP projections;
the vision tower and merger stay frozen. At the end of a phase the last checkpoint's adapter is merged into its base in
bf16, and the next phase starts from that merged model with a new adapter and a new optimiser state.
vLLM~\citep{kwon2023vllm} serves rollouts. The SFT data keep teacher trajectories in which every cell ran, every number
quoted in the answer came from a tool output, and the outcome was at least 0.5 (or 1 on lesion-free slices); the SFT
warm start uses the same LoRA at learning rate $10^{-4}$ for two epochs. The earliest RL pilots, full fine-tunes at
learning rate $10^{-6}$ with unscaled advantages, made little progress; the recipe that learned changed the
parameterisation (LoRA), the learning rate and the advantage normalisation together, so no single change can be credited.

\paragraph{Sampling and optimisation.} The frozen evaluation samples at temperature 0.6, top-$p$ 0.95 and top-$k$ 20
with three sampling seeds, with 3,072 tokens per turn (2,048 for reasoning), 8,192 per episode and eight turns. Training
rollouts sample at temperature 1.0 with 1,536 tokens per turn (1,024 for reasoning) and the same episode and turn
limits. All RL phases use bf16 weights with a bf16 AdamW that applies stochastic rounding to the update, at a constant
learning rate of $2\times10^{-5}$ with no warm-up; $\beta_1$, $\beta_2$, $\epsilon$, weight decay and the gradient-norm
clip are the training library's defaults. A step draws four slices through TRL's prompt sampler, seeded by the run's
training seed, and rolls out four episodes per slice; the share of lesion-free slices per step follows the training split.

\paragraph{Advantages.} For a group of $G=4$ rollouts of one slice with rewards $r_1,\dots,r_4\ge0$ and mean $\bar r$,
\[A_i=\begin{cases}(r_i-\bar r)/\bar r, & \bar r>0,\\ 0, & \bar r=0,\end{cases}\]
so $A_i\in[-1,3]$. An episode the environment marks invalid is excluded from its group's mean and from the loss, and $G$
is then the number of valid members. A group whose rollouts all receive the same reward, including an all-zero group, is
dropped from the loss, as is a group with fewer than two valid episodes. Averaged over steps, 55--77\% of groups carried a gradient across the
eight logged runs of Table~\ref{tab:mitigations}.

\paragraph{Policy loss.} Each assistant turn is one training row: the prompt token ids the rollout engine rendered,
including earlier reasoning, followed by the token ids it sampled, so nothing is re-tokenised. Every row carries its trajectory's advantage $A_i$ (scaled per turn under own-answer
credit, Appendix~\ref{app:credit}). The loss covers only the sampled assistant tokens, including reasoning, tool-call and
answer tokens; tool outputs, the system prompt and the image are context only. With
$\rho_{it}=\min\{3,\exp(\log\pi_\theta(y_{it}\mid h_{it})-\log\pi_\text{sample}(y_{it}\mid h_{it}))\}$ an importance
weight for the gap between the trainer's policy and the one that sampled, at most one optimiser step stale because the
next round is sampled while the current one trains,
\[\mathcal L_\text{PG}=-\frac{1}{N}\sum_{i,t}m_{it}\,\mathrm{sg}[\rho_{it}]\,\tilde A_{it}\log\pi_\theta(y_{it}\mid h_{it}),\]
where $m_{it}$ masks the trained tokens, $N=\sum_{i,t}m_{it}$ counts them over the step (token-level normalisation, as
in DAPO~\citep{yu2025dapo}), $\mathrm{sg}$ stops gradients and $\tilde A_{it}$ is the row's advantage. The PPO ratio is taken
against the trainer's own pre-step policy, which with one optimiser step per round equals the current policy, so its clip
($\epsilon=0.2$) never binds; only $\rho_{it}$ corrects for the stale sampler. Turns the engine truncated, empty turns and
turns whose every call was rejected train only when their advantage is negative. Each optimiser step accumulates
gradients over the 16 episodes of its four slices, with no reference-policy KL; truncated episodes are not masked.

\paragraph{Distillation term.} Answer distillation adds, to $\mathcal L_\text{PG}$,
\[\beta(k)\,\frac{1}{Z}\sum_{i,t}m_{it}\,g_{it}\,\mathrm{KL}\big(\pi_\theta(\cdot\mid h_{it})\,\big\|\,
\mathrm{sg}[\pi_\theta(\cdot\mid h_{it},z_{it})]\big),\qquad Z=\sum_{i,t}m_{it}\,g_{it},\]
the full-vocabulary reverse KL, at temperature 1.0, from the policy to the same policy, evaluated without gradient on the
current parameters, given the privileged note $z_{it}$; $\rho$ multiplies only $\mathcal L_\text{PG}$. The gate $g_{it}$
is 1 only on the answer turn (the last assistant turn, when the episode ended with a text reply and no tool call) of an
episode whose earlier calls produced a hint, so unhinted turns and episodes that ran out of turns or tokens enter
neither the sum nor $Z$. A lesion counts as found for the gate when a single focal box that a call inspected or a
region-listing helper returned covers at least a quarter of its area, a looser criterion than the reward's evidence
term. The note is appended, after a newline, to the last user or tool message before the answer turn. On a lesion slice
it reads ``Your inspections so far confirm a lesion at [$x_1$, $y_1$, $x_2$, $y_2$].'', followed by ``All focal lesions
on this slice have been inspected.'' or ``At least one additional lesion remains uninspected elsewhere; keep searching
before answering.''; on a lesion-free slice whose hemispheres were examined it reads ``Both hemispheres were examined
and no focal lesion is present.''. Every note ends with ``Do NOT mention this note in your reasoning or answer.''. Hinted
tokens are distilled whatever their advantage sign, including reasoning and termination tokens of the answer turn, but
not in groups dropped from the loss. $\beta(k)=0.15$ for 32 steps and then decays to 0 along a cosine over the last
eight.

\paragraph{Stage-2 reward.} With the policy reward the episode reward is $R'=R+0.25\,R_\text{policy}\in[0,1.25]$. Because
advantages are divided by the group mean, adding a term that is equal across a group's rollouts lowers the magnitude of
that group's advantages, so the term can change optimisation strength independently of the behaviour it scores.

\section{Environment and runtime inspection logging}
\label{app:env}

The verbatim system prompt, answer schema and the prompt-instruction variant of Section~\ref{sec:wc} are in the
released code.

\paragraph{Helpers.} Cells may call six helpers, each returning a small dictionary: crop statistics for a box (with a
robust $z$-score against the whole head); a left-right comparison of a box with its mirror across the estimated midline
(or of the two halves, with the most asymmetric areas); connected regions within an intensity range; the distribution of
intensities within a display window; an intensity profile along a line; and the focal-anomaly helper. For a patch size $p$
(any integer from 8 to 96 pixels, default 24), the scan scores each head block of side $p/4$ by its robust $z$ against a
ring of head blocks between $0.5p$ and $1.5p$ away (median and $1.4826\times$MAD) and by its difference $a$ from the
mirrored block, ranks blocks by $s=|z|+2\min\{|z|,\max(\mathrm{sgn}(z)\,a,0)\}$, so that a contrast corroborated by
one-sided asymmetry outranks a symmetric one by up to three to one, and returns the top candidates whose centres are at
least $p$ apart. On 300 synthetic slices with 10--15~px lesions the scan ranks the lesion first in 90\% of cases.

\paragraph{Confinement.} Cells run under two layers. A static guard and a restricted namespace allow a subset of NumPy
and refuse other imports and any file, operating-system, underscore or frame access. Each episode then runs as a
per-session unprivileged user with no supplementary groups and no new privileges, under a seccomp filter that refuses
socket creation and a 512~MiB address-space limit; directories holding the inputs, gold boxes, outputs, caches and
credentials are closed to every user but root. Before every evaluation, a probe cell run without the static guard must
fail to list the evaluation set, the outputs, the caches and the run directories, find no credential in any readable
process environment, and fail to open a socket.

\paragraph{Inspection logging.} The runner records the region of every boxed read (at most six per cell) and prints the
log after a per-cell random nonce that the cell cannot read; the host accepts only a well-formed log after the last
nonce line. A cell that raises, times out or is refused credits no region. Regions that a helper merely returns, such as
focal-anomaly candidates, are not counted as inspected.

\section{Data and reference boxes}
\label{app:data}

Slices are taken in the axial plane of each volume, percentile-windowed, cropped to a square about the head or
brain foreground with an 8\% margin, and resampled to $480\times480$ pixels. Boxes enclose connected components of the
segmentation mask in the slice; components under 5~mm$^2$ in plane are dropped, components closer than 5~mm (12~mm for
MSLesSeg, whose scattered lesions are read as clusters) share one box, and merged groups smaller than the larger of
5~mm$^2$ and 0.1\% of the foreground are dropped. Each lesion volume contributes up to two key slices, those with the
largest union of boxes at least three slices apart, excluding slices whose largest box is in the smallest size bin, and
one lesion-free slice; each IXI volume contributes four slices. Lesion-free and IXI slices come from slices whose
foreground is at least half the largest and that lie 15 to 110~mm below the vertex, so that they show brain rather than
skull base or neck. IXI slices are included both as acquired and skull-stripped with HD-BET, and the manifest caps each
cohort at 35\% of lesion slices and keeps lesion-free slices at 22\% within the skull-present and skull-stripped strata,
so that skull presence carries no information about lesions. Splits are by case identifier, taken as the patient
(but see below). The reference boxes therefore describe the target abnormalities each cohort segments, not every
finding on a slice; an unmatched prediction is not necessarily clinically spurious. NOVA's boxes are expert-drawn
consensus boxes~\citep{bercea2025nova}. Of the 1,248 test boxes, 21 are under 5~mm in equivalent diameter, 155 are
5--10~mm, 220 are 10--20~mm and 852 are at least 20~mm.

\paragraph{Patients also in training.}\label{app:overlap}
After all test runs, we compared every evaluation image with the 4,451 training images (training slices, the SFT
episodes' images and the stage-2 pool) by exact pixel hash and by the correlation of high-pass-filtered $128\times128$
copies, the better of plain and mirrored; shifted, re-contrasted and recompressed copies score at least 0.6, and two
slices of one volume about 0.09. Every pair above 0.6 was reviewed side by side. MSD Task01 lists some patients under
two case identifiers, and 27 of the 312 patients in the test split as built (108 slices, all MSD tumours) are patients
also in training, six as the identical scan. Every test number in this paper excludes them and is recomputed from the
frozen-evaluation predictions; nothing was rerun, and removing them changes the sign of no comparison. Three further patients are
undecided and kept; excluding them as well moves no paired difference by more than 0.3. The development split has the
same problem (11 of its 161 patients); rescoring dev300 without them changes no selection, and development-set tables
report all 300 slices. NOVA has no exact or near-duplicate match (largest correlation 0.48).

\paragraph{NOVA imaging planes.} NOVA publishes no per-slice imaging plane. We labelled every NOVA slice visually as
axial, coronal or sagittal from contact sheets (684, 120 and 102 slices with 819, 147 and 102 boxes); where a caption
names exactly one plane the label agrees for 482 of 492 slices, and in each of the ten disagreements the image shows the
labelled plane and the caption describes another panel. This is a non-clinical visual audit; NOVA itself reports 548
axial, 140 coronal, 64 sagittal and 154 unknown.

\section{Reward and stage-2 details}
\label{app:reward}

On a lesion-free slice, a correct empty answer counts as inspected if focal reads (boxes no larger than a quarter of the
head) cover at least 20\% of each hemisphere, or if the whole-slice left-right comparison was called. The evidence term
counts a gold box as supported if one logged region covers at least 80\% of it and is no more than twice its width and
twice its height (up to four times its area), so that whole-image reads support nothing; it counts coverage, not
recognition of the lesion. Because $O_\text{cal}$ is clipped at zero, a wholly wrong answer receives no additional
confidence penalty, and averaging over $|P|$ makes the penalty depend on the number of boxes. Matching maximises total
IoU before the 0.1 threshold is applied and before the oversize factor enters $q_i$, so it need not maximise
$\sum_i q_i$; the evaluation scorer instead matches greedily in confidence order at IoU 0.3. Table~\ref{tab:rewardcases}
lists every case. The whole-slice comparison alone satisfies the healthy-slice requirement, and almost every episode
makes it (94.3--100\% across checkpoints), so the requirement is weak: on the lesion-free test slices the global call
alone carried 12\% of the released checkpoint's empty answers and 16\% of outcome RL's, but 98\% of answer
distillation's.

\begin{table}[h]
  \centering
  \caption{\textbf{Reward in every case.} $O$ uses the Hungarian matches $M$ at IoU $\ge0.1$; unmatched predictions
  have $q_i=0$. ``Inspected'' is the bilateral-inspection criterion above.}
  \label{tab:rewardcases}
  \small
  \begin{tabularx}{\linewidth}{@{}llX@{}}
    \toprule
    Gold boxes & Answer & Reward terms \\
    \midrule
    Present & Boxes & $O=\sum_i q_i/(|G|+|P|-|M|)$; $O_\text{cal}=\max(0,O-0.15\cdot\frac{1}{|P|}\sum_i(c_i-q_i)^2)$; $E$ as
      defined \\
    Present & Empty list & $O=0$, no confidence penalty, $E=0$ \\
    None & Boxes & $O=0$, so $O_\text{cal}=0$; $E=0$ \\
    None & Empty list & $O=1$ if inspected, else 0; no confidence penalty; $E=0$ \\
    Any & Missing or malformed & $R=0$: no parsable final JSON block, keys other than \texttt{boxes} and
      \texttt{search\_complete}, more than ten boxes, a box outside the frame or with $x_1\ge x_2$ or $y_1\ge y_2$, or a
      missing or out-of-range confidence \\
    Any & Turn cap or token budget reached & $R=0$ (no answer) \\
    \bottomrule
  \end{tabularx}
\end{table}

\subsection{Stage-2 synthetic lesions and the development-set factorial}
\label{app:forger}

\paragraph{Renderer.} Lesions are rendered on healthy IXI training slices inside HD-BET brain masks. A lesion program
chooses one of six kinds (focal, ring, subtle and multifocal primitives, plus focal and ring lesions with an oedema halo),
one of two contrast tiers and one of two size tiers (radius 6--12 or 30--60 pixels, area at most 22\% of the brain),
giving 24 cells. Placement avoids cerebrospinal fluid, ring lesions must reach a rim contrast-to-noise ratio of 1.6, and
oedema halos are weighted towards white matter. A quarter of forged rows are sham renders that pass through the same
resampling and noise chain without a lesion, to reduce the chance that processing artefacts alone predict a lesion.

\paragraph{Proposal.} We probed outcome RL on 192 lesion renders (eight per cell) and 64 sham renders, each played with
two sampling seeds with and without tools (16 episodes per cell and mode), and scored each cell by
$U(c)=4S_t(1-S_t)(1-S_d)$, where $S_t$ and $S_d$ are success rates with and without tools, a learnability score in the
spirit of curriculum methods~\citep{dennis2020paired,jiang2021plr,parkerholder2022accel,rutherford2024noregrets,liu2026spade}.
$U$ favours cells that tools solve about half the time and direct reading does not; it measures learning potential with
tools rather than regret, and remains positive where tools are worse than direct reading. The proposal
$q(c)=0.8\,\mathrm{softmax}(U_c/0.1)+0.2\,\mathrm{uniform}$ uses Beta(1,1) posteriors, a minimum share of 8\% per
lesion kind, and excludes seven cells whose gate acceptance fell below 30\%; its normalised entropy is 0.836. The
proposal is fitted once and not updated during training. The static arm draws cells uniformly. The
fitted proposal did not outperform uniform sampling (Table~\ref{tab:dev300}; test 27.96 for the forged arm against 31.99
for the static arm).

\begin{table}[h]
  \centering
  \caption{\textbf{Stage-2 arms on dev300} (tools unless marked direct, three sampling seeds). R30 by gold-box size (small/mid/large);
  FP30: false positives at IoU 0.3 over the 300 slices (per 100 slices, divide by 3); IXI is the share of 30
  lesion-free IXI slices given any box; Ans.\ is the share of episodes that answered.}
  \label{tab:dev300}
  \small
  \setlength{\tabcolsep}{3.5pt}
  \begin{tabular}{@{}lccccccc@{}}
    \toprule
    Arm & \mapt & AP@0.5 & FP30 & R30 (S/M/L) & IXI (\%) & Ans. & Calls \\
    \midrule
    Outcome RL (start) & 32.09\ci{23.5}{41.9} & 18.06 & 87 & 2.0/20.6/58.2 & 11.1 & 0.998 & 5.58 \\
    Outcome RL, direct & 19.61\ci{13.0}{26.9} & 5.27 & 124 & 0.0/7.7/47.8 & 10.0 & 0.942 & 0.00 \\
    Static & 32.71\ci{24.0}{41.9} & 18.73 & 84 & 2.0/18.9/59.0 & 13.3 & 0.998 & 5.81 \\
    Static + policy reward & 31.34\ci{23.1}{40.1} & 17.89 & 115 & 2.0/18.6/58.6 & 16.7 & 0.990 & 6.57 \\
    Forged, seed 3 & 29.39\ci{21.7}{38.2} & 16.27 & 72 & 2.0/18.6/52.8 & 7.8 & 0.944 & 6.27 \\
    Forged + policy reward, seed 3 & 31.56\ci{23.6}{40.7} & 16.40 & 76 & 2.0/17.1/60.6 & 11.1 & 1.000 & 5.21 \\
    Real only & 28.62\ci{21.3}{37.3} & 17.31 & 201 & 5.2/19.5/56.6 & 27.8 & 0.988 & 6.80 \\
    Forged, seed 4 & 28.82\ci{21.3}{37.8} & 16.84 & 42 & 0.7/10.0/57.6 & 2.2 & 1.000 & 4.54 \\
    Forged + policy reward, seed 4 & 27.28\ci{19.7}{35.5} & 14.95 & 87 & 2.6/15.0/50.8 & 3.3 & 1.000 & 3.24 \\
    \bottomrule
  \end{tabular}
\end{table}

\section{Evaluation protocol and evidential status}
\label{app:seals}

\paragraph{Scorer.} Within each image, predictions in descending confidence (ties keep submission order) each take the
unmatched gold box of highest IoU and are true positives if that IoU is at least 0.3. All predictions are then pooled
across images and ranked by confidence, precision is made non-increasing, and it is averaged at 101 recall points, with
recall over all gold boxes. An episode with no parsable
answer contributes no boxes; the answer parser rejects any answer with more than ten boxes, a box outside the frame or
with zero or negative extent, or a missing confidence, so at most ten boxes per image reach the scorer and no clipping is
applied. Because the agent emits coarse confidences, many predictions tie, and AP depends on how ties are
ordered~\citep{reinke2024pitfalls}; like COCO, our scorer processes tied predictions one at a time in record order.

\paragraph{Bootstrap.}
\label{app:bootstrap}
Each draw resamples clusters with replacement: patients on the internal splits (the test \texttt{case} field equals the
manifest patient for all 1,063 slices) and cases on NOVA, whose 281 case identifiers map one-to-one to distinct Eurorad
cases; whether two Eurorad cases share a patient cannot be checked, so we call NOVA intervals case-clustered. NOVA cases
hold 1 to 17 slices. A cluster drawn $k$ times contributes its slices, predictions and reference boxes $k$ times to the
pooled ranking. AP is computed for each sampling seed and the three values averaged, in the point estimate and in each
draw. Within a slice, tied confidences keep submission order; across slices, the pooled ranking is a stable sort over
the concatenated draw, so the tie-break varies between draws.

\paragraph{Frozen evaluation protocol.} The evaluation protocol was fixed before test access, and each frozen model
ran on the test split once; infrastructure failures (request timeouts, crashed containers) invalidate a run, whereas
agent errors (failed cells, an exhausted turn or token budget, malformed answers) are scored against the policy. The
frozen evaluation comprises 26 valid runs: nine on the
test split with tools, eleven on NOVA with tools (the nine of Table~\ref{tab:main} and the two stage-2 arms at training
seed 4) and six on NOVA without tools. Three operational incidents ended test-split runs before a valid run; each was voided and
repeated on validity grounds alone. In one, the released checkpoint's first test run finished with seven
retried request timeouts and scored 31.10 (seen before the decision); its valid rerun scored 30.90, the value reported.
Table~\ref{tab:status} gives the status of each analysis. Compute came from partner credits: Modal (\$342.52), Hugging
Face Jobs (\$146.47, plus smaller later jobs), Nebius Token Factory (\$70.76 for teacher trajectories, plus \$19.03 for
two API-served references) and White Circle (no charge).

\begin{table}[h]
  \centering
  \caption{\textbf{Evidential status of each analysis.} ``Frozen'' means fixed before the test split was opened; this
  is a frozen protocol, not a statistical preregistration, and no interval is adjusted for multiplicity.}
  \label{tab:status}
  \small
  \begin{tabularx}{\linewidth}{@{}Xl@{}}
    \toprule
    Analysis & Status \\
    \midrule
    Nine-model comparison on test and NOVA with tools (Table~\ref{tab:main}) & Frozen \\
    NOVA direct-mode runs and the interaction (Table~\ref{tab:benefit}) & Frozen runs; interaction computed afterwards \\
    Sham and placeholder controls; outcome-RL seeds 11 and 12 & Retrospective, exploratory \\
    Follow-up arms (Table~\ref{tab:mitigations}) & Exploratory \\
    Stage-2 policy-reward comparison at seed 4 & Frozen runs; comparison computed afterwards \\
    Helper, detector and external VLMs; semantic answer reader & Exploratory; reader defined post hoc \\
    All other breakdowns, controls and checks in this appendix & Exploratory; computed afterwards \\
    \bottomrule
  \end{tabularx}
\end{table}

\paragraph{Open controls.}
\label{app:notrun}
The experiments do not include the following controls, so the explanations they would test remain open: direct inference with the agent's 8,192-token budget; an outcome-RL baseline without the evidence term and
the healthy-slice inspection requirement; direct-only RL from the same SFT checkpoint; gold-answer or prospective-credit
comparators; an eligibility-matched own-answer arm (own-answer weights only in episodes with a verified true positive);
a hardware bridge and further same-hardware seeds; a replacement drawn from real helper outputs on other images or
regions; stronger supervised detectors; and a blinded clinical audit of diagnostic statements.

\subsection{Results across conditions}
\label{app:overviewfig}
\begin{figure}[h]
  \centering
  \includegraphics[width=\linewidth]{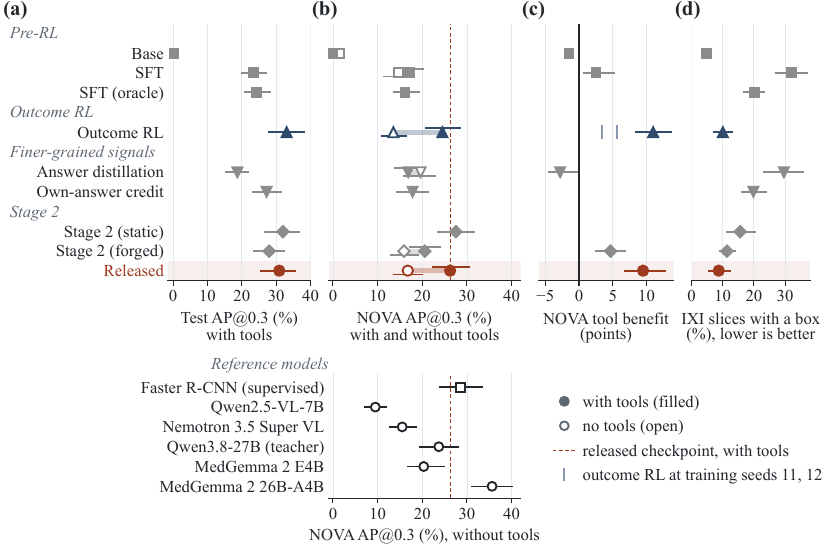}
  \caption{\textbf{Results across conditions}, in the row order and groups of Table~\ref{tab:main}. (a) Test-split
  \mapt\ with tools. (b) NOVA \mapt\ with tools (filled) and, for the models run without tools, without (open).
  (c) NOVA tool benefit in points for the models run in both modes; ticks on the outcome-RL row mark the replicates at
  training seeds 11 and 12. (d) Share of lesion-free IXI test slices given any box. Bottom, on the axis of (b):
  reference systems without tools on NOVA, a supervised Faster R-CNN (square) and external VLMs (circles; one answer
  turn per episode, three sampling seeds, MedGemma~2 with its native box convention), every VLM scored with one answer
  reader defined post hoc (strict-schema values in Table~\ref{tab:external}); the dashed line marks the released
  checkpoint with tools. The detector's test \mapt, 68.73\ci{64.31}{73.11}, lies beyond the axis of (a). Error bars are
  95\% intervals clustered by patient (test) or case (NOVA); Base has no tool-benefit interval.}
  \label{fig:main}
\end{figure}

Figure~\ref{fig:main} shows every model of the frozen evaluation on test and NOVA, with the reference systems of
Section~\ref{sec:external} on the NOVA axis.

\subsection{Published NOVA numbers}
\label{app:external}

NOVA has not released evaluation code, and published NOVA numbers appear to use definitions other than our pooled
COCO-style AP, which agrees with pycocotools to machine precision on every run. Two of the three published NOVA \mapt\
values exactly reproduce precision calculated from the published TP and FP counts, TP30/(TP30+FP30) (for example
406/1078 = 37.66 for Qwen2.5-VL-72B), a quantity that ignores missed lesions and confidence. WALDO~\citep{kainz2026waldo}
reports the share of images whose best box reaches IoU 0.3, which its released metric code reproduces from its released
per-image results (43.5 for its full method with Qwen2.5-VL-72B), an image hit rate without ranking or a false-positive
penalty. Eight of the 14 rows of BrReMark's~\citep{li2026brremark} Table~1 equal lesion recall computed from the
accompanying TP counts to within 0.05 points on each benchmark and none equals precision; because the protocol does not
define its AP, we do not compare these values with pooled COCO AP. By these alternative definitions the released
checkpoint has an image hit rate of 36.6 and a precision of 58.0\%, neither a paired comparison.

\section{Simpler and external systems}
\label{app:helper}

\paragraph{Helper alone.} The detector family takes the focal-anomaly helper's top-$k$ candidates
($k\in\{1,2,3,4,6,8\}$, the helper's maximum being eight) at patch size $p\in\{16,24,32,48,64,96\}$, drops candidates
below a score threshold ($\{0,4,8,12,20,30\}$), optionally grows each candidate into a box from the thresholded region
around it (window of three or five patches) and optionally merges touching or nearby boxes; confidence is $s/(1+s)$ for
the helper's own score $s$. Of 1,944 configurations, the best on dev300 (6.00\ci{3.60}{10.43}) was $p=96$, eight
candidates, no threshold and growing over a three-patch window, and was frozen before the test or NOVA slices were
processed; on NOVA the same configuration is also the best one, so the result is also the ceiling of this family there.
It scores 9.60\ci{7.20}{12.67} on test and 5.74\ci{4.52}{7.74} on NOVA, with 7.45 and 7.34 false positives per image.
Its recall on test is comparable to the released checkpoint's (38.5\% against 36.3\%), but
its precision is 6\% against 60\%; it flags every lesion-free IXI test slice and finds almost no lesions under 2\% of
the frame. The released checkpoint's hits include lesions the helper's list misses: 12.8 of its 36.3 recall points on
test and 12.7 of 31.8 on NOVA. The base model with tools scores below the helper (9.39 points lower on test, 5.72 on
NOVA). A learned ranker over its candidates was not tested.

\paragraph{Supervised detector.} Faster R-CNN with a ResNet-50-FPN backbone and COCO-pretrained weights was trained once
with the torchvision reference recipe (batch 8, SGD at learning rate 0.01, 12 epochs, horizontal flips) on the
480-pixel training slices replicated to three channels; the epoch (9) was chosen on dev300 (61.43 \mapt), after which
the test split and NOVA were each evaluated once. Its outputs keep boxes with score at least 0.05 after non-maximum
suppression at IoU 0.5, at most ten per slice (the agent's answer cap), with each box's score as its confidence. On test
it scores 68.73\ci{64.31}{73.11} (AP@0.5 57.41; recall 79.2\%, precision 27.4\%) and draws a box on 25.4\% of
lesion-free IXI slices; on NOVA it scores 28.57 (20.66 at AP@0.5). A self-configuring medical detector such as
nnDetection~\citep{baumgartner2021nndetection}, a 2D segmentation network with connected-component boxes, or a
YOLO-family detector was not tried, so the comparison may understate supervised detection.

\subsection{External VLMs}
\label{app:vlms}

\begin{table}[h]
  \centering
  \caption{\textbf{External VLMs on NOVA in direct mode} (three sampling seeds, frozen-evaluation prompt and per-turn cap, pinned
  scorer). Parse is the share of episodes whose answer parses. The last column is the released checkpoint with tools
  minus the baseline. Rows are scored with the strict answer schema except those marked ``semantic'', which use one
  reader defined post hoc and applied to every external model; it leaves every other row unchanged apart from the
  pixel-prompt 26B-A4B run (0.07, parse 28.9\%). ``Native'': MedGemma~2 asked for Gemma's $[y_1,x_1,y_2,x_2]$ 0--1000
  convention, converted to pixels before scoring; ``pixel'' runs are shown only for their parse rate. The detector is
  trained on our 4,351 training slices. R30 and P30 are recall and precision at IoU 0.3, averaged over the three seeds
  (not computed for the semantic Nemotron row).}
  \label{tab:external}
  \footnotesize
  \setlength{\tabcolsep}{3.5pt}
  \begin{tabular}{@{}lcccccc@{}}
    \toprule
    Model & \mapt & R30 & P30 & FP/image & Parse & \stackhead{Ours (tools)}{$-$ model} \\
    \midrule
    Qwen2.5-VL-7B-Instruct & 9.49\ci{7.06}{11.82} & 22.4 & 26.9 & 0.72 & 99.0\% & $+16.76$\ci{+13.54}{+20.60} \\
    Nemotron 3.5 Super VL (API) & 8.57\ci{7.00}{10.59} & 12.7 & 43.5 & 0.19 & 54.6\% & $+17.67$\ci{+14.12}{+21.33} \\
    \quad semantic (post hoc) & 15.51\ci{12.63}{18.69} & & & & 85.4\% & $+10.73$\ci{+7.54}{+14.17} \\
    Qwen3.8-27B, teacher (API) & 23.70\ci{19.47}{27.94} & 28.2 & 51.7 & 0.31 & 76.2\% & $+2.54$\ci{-0.11}{+5.82} \\
    MedGemma 2 E4B, pixel & 0.09\ci{0.00}{0.29} & & & & 52.1\% & \\
    MedGemma 2 E4B, native & 20.33\ci{16.80}{24.82} & 29.7 & 60.0 & 0.23 & 100\% & $+5.91$\ci{+2.58}{+8.76} \\
    MedGemma 2 26B-A4B, pixel & 0.08\ci{0.01}{0.37} & & & & 26.9\% & \\
    MedGemma 2 26B-A4B, native & 10.97\ci{8.81}{12.97} & 11.8 & 66.0 & 0.07 & 42.8\% & $+15.28$\ci{+12.16}{+18.94} \\
    \quad semantic (post hoc) & 35.63\ci{31.03}{40.23} & 40.1 & 64.6 & 0.26 & 86.8\% & $-9.39$\ci{-12.78}{-5.88} \\
    \quad semantic, own sampler & 35.38\ci{31.11}{39.59} & 39.5 & 63.8 & 0.26 & 86.3\% & $-9.14$\ci{-12.25}{-5.69} \\
    Faster R-CNN, trained on our data & 28.57\ci{23.87}{33.48} & 46.0 & 23.4 & 1.77 & & $-2.33$\ci{-5.85}{+1.28} \\
    \midrule
    Ours, direct & 16.75\ci{13.51}{20.21} & 25.6 & 45.6 & 0.36 & & \\
    Ours, tools & 26.24\ci{22.21}{30.71} & 31.8 & 58.0 & 0.27 & & \\
    \bottomrule
  \end{tabular}
\end{table}

\paragraph{Serving.} Qwen2.5-VL-7B~\citep{bai2025qwen25vl} and both
MedGemma~2~\citep{medgemma2_2026} models ran on the frozen evaluation's vLLM image with their own chat templates and no reasoning or tool-call parser;
the evaluation ran without credentials. Nemotron~3.5 Super VL~\citep{nemotron35_2026} and Qwen3.8-27B were served by Nebius Token Factory with
thinking on; the reasoning budget cannot be enforced through the API, seeds are only as reproducible as the provider
makes them, and 11.8\% and 23.8\% of their episodes reached the 3,072-token cap before answering, scored as no answer.
MedGemma~2 was sampled with the frozen evaluation's settings (temperature 0.6, top-$p$ 0.95, top-$k$ 20), whereas its model card
recommends Gemma~4's defaults (temperature 1.0, top-$p$ 0.95, top-$k$ 64); rerun with those settings (``own sampler''),
the native-prompt 26B-A4B model scores 13.76\ci{11.63}{15.65} under the strict schema (parse 46.3\%) and
35.38\ci{31.11}{39.59} under the semantic reader; E4B was not rerun.

\paragraph{Answer readers.} The semantic reader takes the last fenced JSON block (otherwise the last balanced object
with a \texttt{boxes} key), ignores extra top-level keys and makes \texttt{search\_complete} optional, keeps only each
item's box and confidence, leaves an answer with any item lacking a numeric confidence invalid (no imputation), reads
boxes in the convention the model was prompted for, and then applies the parser's geometric checks. It materially
changes two models, MedGemma~2 26B-A4B with the native prompt and Nemotron~3.5 Super VL, whose failures were answers
outside a fenced block and, for 26B-A4B, a \texttt{label} key on each box (1,540 of 2,718 answers), which the strict
parser rejects; our own runs are unchanged.

\paragraph{Box conventions.} With the prompt's pixel-frame instruction, both MedGemma~2 models answer in Gemma's
convention~\citep{gemma4docs}, so nearly every box falls outside the frame (reading those answers $y$-first on the
0--1000 grid after the run gives 21.37 for E4B and 24.03 for 26B-A4B, against 5.00 and 3.72 read $x$-first). We
therefore re-ran both with the box sentence of the prompt describing the native convention and converted answers to
pixels before the unchanged parser and scorer. Every other model is scored in the $480\times480$ pixel frame the prompt
requests; rescaling Qwen2.5-VL-7B's boxes from its processor's $476\times476$ frame changes its score by
$-0.14$\ci{-0.36}{+0.24}, and we report the unrescaled value.

\section{Tool-output controls, evidence acquisition and confidence}
\label{app:controls}

Both replacements are applied after the cell has run, during the episode. The sham redraws every number of the output in
its own format (sign, digit counts, decimal point) except literals echoed from the cell's code, so it keeps the output's
characters at every non-digit position; it can still produce out-of-frame coordinates or inconsistent statistics. The
placeholder removes the content altogether but keeps the multi-turn protocol and the code the model writes; it is the
closest analogue of the format-only condition of \citet{guo2026withtools}, and we have no counterpart to their
result-only condition. Sham minus placeholder is $-1.41$\ci{-2.83}{+0.25} for SFT, $-2.41$\ci{-4.14}{-0.97} for outcome
RL and $-0.10$\ci{-1.36}{+1.87} for the released checkpoint (absolute scores in Table~\ref{tab:controls}). Over the three outcome-RL runs (case-clustered, checkpoints
held fixed) the mean interaction with SFT is $+0.48$\ci{-1.37}{+2.36} on real minus placeholder and
$+0.66$\ci{-0.98}{+2.63} on real minus sham.

\begin{table}[h]
  \centering
  \caption{\textbf{Tool-output controls on NOVA} (\mapt, three sampling seeds). The real and direct columns follow the
  frozen-evaluation protocol (seeds 11 and 12 were trained afterwards); the sham and placeholder runs are exploratory. Paired differences in Table~\ref{tab:benefit}.}
  \label{tab:controls}
  \small
  \begin{tabular}{@{}lccccc@{}}
    \toprule
    Condition & Real & Sham & Placeholder & Direct & Placeholder $-$ direct \\
    \midrule
    SFT & 17.15 & 11.86 & 13.28 & 14.64 & $-1.36$\ci{-2.86}{+0.79} \\
    Outcome RL & 24.52 & 15.05 & 17.47 & 13.53 & $+3.93$\ci{+1.91}{+6.09} \\
    Released & 26.24 & 19.53 & 19.63 & 16.75 & $+2.88$\ci{+0.64}{+4.75} \\
    Seed 11 & 24.32 & 20.87 & 20.74 & 20.95 & $-0.21$\ci{-2.44}{+1.59} \\
    Seed 12 & 15.96 & 11.04 & 13.53 & 10.28 & $+3.25$\ci{+1.97}{+4.93} \\
    \bottomrule
  \end{tabular}
\end{table}

\paragraph{Evidence acquisition.}
\label{app:evidence}
We rebuilt each NOVA tools-mode episode's inspected regions from its transcript: boxed reads from helper outputs and
literal call arguments, nothing from failed cells, at most six reads per cell. This is a lower bound on what the runner
logged (reads computed in loops and never printed are missed); on the lesion-free test slices the same parser
reproduces the logged inspection gate for all 3,876 empty answers. The unit is a (gold lesion, sampling seed) pair (Table~\ref{tab:evidence}).
``Inspected'' means one turn's focal reads cover at least half the lesion; ``evidence-supported'' is the training
criterion of Section~\ref{sec:reward}; ``helper-listed'' means one of the agent's own focal-anomaly candidates overlaps
the lesion (IoU at least 0.1 or centre inside). A rescued lesion is found with tools and missed by the same checkpoint's
direct run at the same sampling seed, split by whether the frozen helper-only detector (Appendix~\ref{app:helper}) finds
it. After outcome RL, found lesions were inspected more often than missed ones (difference 25.5\ci{19.3}{31.6} points)
and met the evidence criterion more often (43.8\ci{38.4}{48.8}); about half of the missed lesions were also inspected
but not reported, so misses divide between incomplete search and misinterpretation. The replicates inspect far fewer
focal regions per episode by the end of training (5 to 8, against 15 in the principal run), although their tool calls
at evaluation are similar (4.2 to 5.8, against 5.6).

\begin{table}[h]
  \centering
  \caption{\textbf{Evidence acquisition on NOVA} (tools mode; \% of lesion-seed pairs; intervals case-clustered). The
  last column is the mean turn of first inspection among inspected lesions, counting turns from 0.}
  \label{tab:evidence}
  \footnotesize
  \setlength{\tabcolsep}{3pt}
  \begin{tabular}{@{}lcccccc@{}}
    \toprule
    & $n$ & Inspected & \stackhead{Evidence-}{supported} & \stackhead{Helper-}{listed} & \stackhead{Neither inspected}{nor listed} &
      \stackhead{First}{turn} \\
    \midrule
    Outcome RL, found & 960 & 79.4 & 64.3 & 64.9 & 7.3 & 0.94 \\
    \quad of which rescued, helper misses & 228 & 96.5\ci{93.8}{98.9} & 70.2 & 62.3 & 2.2\ci{0.4}{4.1} & 0.81 \\
    \quad of which rescued, helper finds & 183 & 70.5 & 48.6 & 61.2 & 11.5 & 1.24 \\
    Outcome RL, missed & 2,244 & 53.8 & 20.5 & 48.8 & 22.9 & 1.63 \\
    Released, found & 1,020 & 76.0 & 62.8 & 40.1 & 13.5 & 0.82 \\
    \quad of which rescued, helper misses & 221 & 95.5\ci{91.8}{98.5} & 64.3 & 44.3 & 2.3\ci{0.4}{4.7} & 0.90 \\
    Released, missed & 2,184 & 51.8 & 17.5 & 38.6 & 27.5 & 1.66 \\
    SFT, found / missed & 745 / 2,459 & 74.0 / 36.4 & 57.0 / 17.9 & 67.7 / 53.9 & 7.0 / 31.6 & 1.21 / 1.97 \\
    Seed 11, found / missed & 980 / 2,224 & 64.0 / 30.8 & 59.7 / 12.5 & 56.6 / 42.4 & 13.9 / 39.3 & \\
    Seed 12, found / missed & 724 / 2,480 & 62.6 / 24.7 & 48.9 / 16.1 & 64.6 / 50.9 & 11.2 / 37.1 & \\
    \bottomrule
  \end{tabular}
\end{table}

\paragraph{Confidence ranking and calibration.} Without confidence information outcome RL keeps 70\% of its tool
benefit (Table~\ref{tab:conffree}); SFT's small benefit reverses under both confidence-free schemes, and seed 11's falls
substantially. RL lowers the box-level expected calibration error (ten equal-width bins, event IoU
$\ge0.3$)~\citep{guo2017calibration,naeini2015ece} from 47--51 to 20--28 points because precision rises (from 25--28\%
to 55--60\%), not because stated confidence falls (75--77\% against 78--83\%); the released checkpoint remains
overconfident (NOVA ECE 23.3 points), and these confidences are not calibrated probabilities.

\begin{table}[h]
  \centering
  \caption{\textbf{NOVA tool benefit with and without confidence information} (\mapt, tools minus direct,
  case-clustered intervals). All ones sets every confidence to 1 (record-order ties); random ties average random total
  orders.}
  \label{tab:conffree}
  \footnotesize
  \begin{tabular}{@{}lccc@{}}
    \toprule
    & Stated confidences & All ones & Random ties \\
    \midrule
    SFT & $+2.51$\ci{+0.62}{+5.29} & $-2.45$\ci{-3.30}{-0.17} & $-1.70$\ci{-3.19}{-0.06} \\
    Outcome RL, principal run & $+10.98$\ci{+8.32}{+13.75} & $+7.66$\ci{+5.51}{+10.10} & $+7.66$\ci{+5.79}{+10.47} \\
    Outcome RL, seed 11 & $+3.37$\ci{+0.81}{+5.63} & $+0.93$\ci{-1.30}{+2.97} & $+1.06$\ci{-1.16}{+3.07} \\
    Outcome RL, seed 12 & $+5.68$\ci{+3.87}{+7.89} & $+2.76$\ci{+1.71}{+4.84} & $+3.29$\ci{+1.66}{+4.84} \\
    Released & $+9.49$\ci{+6.66}{+12.84} & $+7.06$\ci{+4.30}{+9.77} & $+6.89$\ci{+4.45}{+10.10} \\
    Answer distillation & $-2.79$\ci{-4.58}{-0.22} & $-3.67$\ci{-4.74}{-1.02} & $-2.85$\ci{-4.36}{-0.75} \\
    \bottomrule
  \end{tabular}
\end{table}

\section{NOVA breakdowns}
\label{app:nova}

\paragraph{Operating points.} Sensitivity at a budget $b$ is the largest lesion sensitivity over confidence cut-offs
(tied confidences kept together, no interpolation, 0 if unattainable) with at most $b$ false positives per image,
computed per sampling seed and averaged. At 0.1, 0.25, 0.5 and 1 false positives per image, tools raise outcome RL's
NOVA sensitivity by 17.4\ci{14.5}{20.6}, 11.3\ci{8.0}{16.7}, 7.2\ci{5.1}{9.6} and 7.2\ci{5.1}{9.6} points (identical
because both modes reach full recall by 0.5), and SFT's by at most 5.2\ci{3.8}{7.8}. The agents' curves flatten at their full recall (about 30\%) by 0.3 false positives per image, whereas the
supervised detector reaches about 40\% at one per image on NOVA and leads outcome RL on test by 27 to 36 points at every
budget. Pointwise intervals are unstable where the curve steps, because few distinct confidences occur; the
answer-distillation runs place 73--75\% of their boxes at the same confidence (0.9), so their curve is nearly flat until
0.5 false positives per image.

\paragraph{Overlap thresholds.} IoU 0.3 follows NOVA's reader-merging threshold and is permissive
(Table~\ref{tab:iou}). At IoU 0.5 the interaction remains for the principal run and the released checkpoint but not at
the two replicate seeds; at IoU 0.1 it is positive at all three seeds. RL therefore raised the tool benefit for coarse localisation in every
run, while gains in tighter localisation were seen in one training lineage only. No model localises well
at IoU 0.75 (AP below 1.2 for every run).

\begin{table}[h]
  \centering
  \caption{\textbf{Interaction on NOVA at IoU 0.1 and 0.5} (AP with tools minus without, minus the same for SFT;
  case-clustered 95\% intervals for fixed checkpoints). The last row is the mean over the three outcome-RL runs with its
  joint case-clustered interval.}
  \label{tab:iou}
  \small
  \begin{tabular}{@{}lcc@{}}
    \toprule
    & IoU 0.1 & IoU 0.5 \\
    \midrule
    SFT tool benefit & $-3.52$\ci{-5.82}{-0.34} & $+2.78$\ci{+1.63}{+4.06} \\
    Outcome RL, principal & $+6.83$\ci{+3.74}{+9.92} & $+4.00$\ci{+2.36}{+5.45} \\
    Outcome RL, seed 11 & $+3.23$\ci{+0.34}{+5.80} & $+0.28$\ci{-1.54}{+1.78} \\
    Outcome RL, seed 12 & $+5.22$\ci{+2.70}{+7.55} & $+0.75$\ci{-0.89}{+1.50} \\
    Released & $+4.95$\ci{+2.01}{+7.53} & $+5.53$\ci{+3.27}{+7.52} \\
    Mean of three RL runs & $+5.09$\ci{+2.70}{+7.28} & $+1.68$\ci{+0.39}{+2.49} \\
    \bottomrule
  \end{tabular}
\end{table}

\paragraph{Planes.} The agent and its helpers were designed for axial slices, and 24.5\% of NOVA slices are not axial
(Table~\ref{tab:planes}; labels from Appendix~\ref{app:data}). Restricted to axial slices, the interaction is 6.95 for
the principal run, and the mean over the three outcome-RL runs is 3.31 (6.95, 0.34 and 2.65; no joint interval
computed), against 4.17 on all slices. The tool benefit is larger off-axis (axial minus non-axial for outcome RL
$-9.39$\ci{-13.59}{-2.92}), mainly because the RL checkpoint's direct-mode performance is lower there. The environment's
midline score has median 0.65 on axial, 0.68 on coronal and 0.46 on sagittal slices; 35\% of sagittal slices still
receive a midline with score at least 0.5, so the symmetry helpers return left-right comparisons across a line with no
anatomical meaning.

\begin{table}[h]
  \centering
  \caption{\textbf{NOVA by imaging plane} (our visual labels): \mapt\ with tools / without, and the interaction with
  SFT on a case-clustered bootstrap restricted to each plane.}
  \label{tab:planes}
  \footnotesize
  \setlength{\tabcolsep}{3pt}
  \begin{tabular}{@{}lccc@{}}
    \toprule
    & Axial (684 slices) & Coronal (120) & Sagittal (102) \\
    \midrule
    SFT, tools / direct & 16.74 / 15.11 & 17.39 / 11.55 & 24.02 / 18.97 \\
    Outcome RL, tools / direct & 24.19 / 15.62 & 26.23 / 8.53 & 27.94 / 10.21 \\
    Released, tools / direct & 27.01 / 18.42 & 22.38 / 10.18 & 28.07 / 18.79 \\
    Tool benefit, outcome RL & $+8.58$\ci{+6.06}{+11.67} & $+17.70$\ci{+10.46}{+24.74} & $+17.74$\ci{+9.37}{+24.07} \\
    Interaction, principal run & $+6.95$\ci{+4.05}{+9.65} & $+11.86$\ci{+4.84}{+18.34} & $+12.69$\ci{+3.77}{+20.24} \\
    Interaction, seed 11 / seed 12 & $+0.34$ / $+2.65$ & $-2.48$ / $+4.04$ & $+6.34$ / $+4.54$ \\
    Interaction, released & $+6.97$\ci{+3.51}{+10.75} & $+6.36$\ci{-0.92}{+12.94} & $+4.23$\ci{-2.89}{+11.31} \\
    \bottomrule
  \end{tabular}
\end{table}

\begin{table}[h]
  \centering
  \caption{\textbf{Recall by lesion size}, IoU 0.3, with true positives summed over three sampling seeds. Internal test
  (tools) by equivalent diameter; differences are outcome RL minus SFT with patient-clustered intervals. NOVA by area
  fraction of the frame (small $<0.5\%$, mid 0.5--2\%, large $\ge2\%$); differences are tools minus direct with case-clustered intervals.}
  \label{tab:sizes}
  \footnotesize
  \setlength{\tabcolsep}{3pt}
  \begin{tabular}{@{}lcccc@{}}
    \toprule
    Test & $<5$~mm (21 boxes) & 5--10~mm (155) & 10--20~mm (220) & $\ge20$~mm (852) \\
    \midrule
    SFT & 14.3 (9/63) & 12.3 (57/465) & 21.8 (144/660) & 37.2 (952/2,556) \\
    Outcome RL & 1.6 (1/63) & 7.7 (36/465) & 18.0 (119/660) & 49.8 (1,272/2,556) \\
    Released & 0.0 (0/63) & 3.2 (15/465) & 12.4 (82/660) & 49.3 (1,261/2,556) \\
    Detector (one run) & 14.3 (3/21) & 43.9 (68/155) & 67.7 (149/220) & 90.1 (768/852) \\
    Outcome RL $-$ SFT & $-12.7$\ci{-25.4}{0.0} & $-4.5$\ci{-8.2}{-0.9} & $-3.8$\ci{-7.5}{-0.6} & $+12.5$\ci{+9.8}{+15.2} \\
    \midrule
    NOVA, tools / direct TP & Small (26 boxes) & Mid (202) & Large (840) & \\
    \midrule
    Outcome RL & 13 / 1 of 78 & 99 / 43 of 606 & 848 / 686 of 2,520 & \\
    \quad tools $-$ direct & $+15.4$\ci{-1.8}{+36.4} & $+9.2$\ci{+4.5}{+15.5} & $+6.4$\ci{+4.2}{+8.7} & \\
    Released & 10 / 1 & 111 / 55 & 899 / 764 & \\
    \quad tools $-$ direct & $+11.5$\ci{-3.2}{+32.1} & $+9.2$\ci{+3.8}{+15.7} & $+5.4$\ci{+3.0}{+7.8} & \\
    \bottomrule
  \end{tabular}
\end{table}

\paragraph{Lesion size and other subgroups.} NOVA small-lesion estimates are imprecise (Table~\ref{tab:sizes}). On the
internal test split, outcome RL raised recall over SFT only for lesions at least 20~mm across and lowered it for 5--20~mm
lesions. Improvements came from three cohorts (ARC, MSD and ReMIND, recall $+19$ to $+27$ points over SFT), with small or
no changes for ISLES, SOOP and multiple sclerosis lesions (MSLesSeg; outcome RL's recall there is 8.0\% against 71.7\%
for the detector). On NOVA, tools helped lesions on single-lesion slices more than those on multifocal slices
(difference $+5.9$\ci{+0.4}{+10.5} points for outcome RL).

\paragraph{Aggregating sampling seeds (exploratory).}
\label{app:fusion}
Boxes from different episodes of one image that overlap at IoU $\ge0.3$ form a cluster with at most one box per
episode; the fused box is the confidence-weighted mean of its members, and its confidence is the members' summed
confidence divided by the number of episodes, a rule chosen on the dev300 outcome-RL run before NOVA was loaded. On NOVA,
fusing the three sampling seeds raises outcome RL from 24.52 to 32.29 ($+7.78$\ci{+6.34}{+9.51}) and the released
checkpoint from 26.24 to 33.41 ($+7.16$\ci{+5.71}{+8.86}), while false positives per 100 slices roughly double (outcome
RL 28.3 to 57.7, released 27.2 to 56.7). These are outside the frozen evaluation, and fusion triples inference.

\section{Finer-grained training signals}
\label{app:credit}

\paragraph{Own-answer observation-likelihood contrast.} For search turn $t$ (every assistant turn before the answer
turn), $h_t$ is the episode's conversation as the rollout engine saw it, from the system prompt through turn $t$'s
assistant message and its tool outputs $o_t$, including earlier reasoning; everything after turn $t$ is dropped, so
later reasoning cannot carry information from $o_t$. The sham context replaces only turn $t$'s tool outputs by
$\tilde o_t$, generated as in Appendix~\ref{app:controls} with a seed fixed by the turn index and the cell's code (error
messages from failed cells are shammed in the same way); earlier outputs stay real. The target $y^*$ is the episode's
own parsed answer, re-serialised as the fenced JSON block the prompt asks for (boxes, confidences and
\texttt{search\_complete}) with an empty reasoning block, and appended as a closing assistant message through the chat
template with the tool definitions present; the rollout server returns its log-probabilities as prompt
log-probabilities at temperature 0, so the scores come from the sampling policy's weights, not the trainer's. Then
\[\Delta_t=\frac{1}{|y^*|}\sum_k\big[\log\pi(y^*_k\mid h_t,o_t,y^*_{<k})-\log\pi(y^*_k\mid h_t,\tilde o_t,y^*_{<k})\big],\]
which favours observations that support the final answer immediately over those that guide later inspection. The turn
weights $w_t=\mathrm{clip}(c\,e^{\Delta_t/0.2},0.5,1.5)$ use the constant $c$, solved exactly on the piecewise-linear
token-weighted sum of the clipped weights, for which $\sum_t w_t n_t=\sum_t n_t$ over the search turns' token counts
$n_t$; the answer turn, and episodes with no answer turn, a single turn, equal $\Delta_t$ or a scoring failure, keep
weight 1. The weights are computed outside the computation graph, and the row advantage is
\[\tilde A_{it}=\begin{cases}A_i\,w_{it}, & A_i>0,\ t\ \text{a search turn},\\ A_i, & \text{otherwise},\end{cases}\]
so a failure is pushed down evenly and only a success's credit moves between its turns. Preserving token-weight mass
does not preserve gradient magnitude or direction, since tokens differ in their score-function gradients and importance
weights.

\paragraph{Training-time and probe evidence.} The own-answer credit training logs hold step-level aggregates without per-turn
$\Delta_t$ or gold boxes, so episodes cannot be compared at training time. Across the 25 training
steps, the mean of the step means of $\Delta_t$ is $+0.028$ (range $-0.020$ to $+0.085$); the step-level correlation with
false positives (Section~\ref{sec:failures}; nominal $p=0.033$) averages over all episodes and both advantage signs, and
consecutive steps are not independent, so it is descriptive only. The probe (Table~\ref{tab:probe}) uses the same
$\Delta_t$ computation on episodes from each checkpoint's dev300 evaluation. Episodes with a false positive list more
boxes (2.00 against 1.22 for the own-answer credit checkpoint), the outcome-RL checkpoint has only three such episodes,
and eval-time episodes carry no advantage, so the probe is consistent with the hypothesised mechanism without
establishing it.

\begin{table}[h]
  \centering
  \caption{\textbf{Eval-time $\Delta_t$ probe} on 32 answered dev300 episodes per checkpoint: episodes whose answer
  contains a false positive (FP30 $\ge1$) minus those without. Boxed: episodes that listed at least one box. The
  $p$-values are nominal and descriptive: episodes differ in box count and lesion burden, and separate within-checkpoint
  tests do not test a difference between checkpoints.}
  \label{tab:probe}
  \small
  \begin{tabular}{@{}llccc@{}}
    \toprule
    Checkpoint & Subset & Episodes (FP / clean) & Difference in mean $\Delta_t$ & Mann-Whitney $p$ \\
    \midrule
    Own-answer credit & all & 10 / 22 & $+0.070$\ci{+0.052}{+0.093} & $3.1\times10^{-5}$ \\
    Own-answer credit & boxed & 10 / 9 & $+0.042$\ci{+0.021}{+0.068} & 0.0022 \\
    Outcome RL & all & 3 / 29 & $+0.011$\ci{-0.025}{+0.053} & 0.62 \\
    Outcome RL & boxed & 3 / 11 & $-0.010$\ci{-0.048}{+0.033} & 0.88 \\
    \bottomrule
  \end{tabular}
\end{table}

\paragraph{Splitting $\Delta_t$ by box (exploratory).} We re-scored the 122 dev300 episodes whose answer holds both a
true and a false positive (76 from own-answer credit, 46 from outcome RL) with per-token log-probabilities of $y^*$
under real and sham observations, and split each turn's contrast over the tokens of each box. The per-token
real-minus-sham gap is no larger for false than for true boxes ($+0.004$\ci{-0.010}{+0.017} nats for own-answer credit,
$+0.004$\ci{-0.016}{+0.024} for outcome RL), and false boxes receive positive $\Delta_t$ roughly in proportion to their
length (47.2\% of positive $\Delta_t$ against 42.4\% of answer-box tokens for own-answer credit). Intervals bootstrap
over episodes.

\paragraph{Follow-up arms.} Each was trained on two H100s from its parent's starting checkpoint with the parent's seed;
the parents trained on two RTX Pro 6000s, so hardware changes with the setting. Verified-finding credit sets $y^*$ to the
answer's true-positive boxes, with their stated confidences, under the scorer's matching (greedy by confidence at IoU
0.3), and falls back to uniform weights when there are none (75\% of training episodes in the first five steps, 51\% in
the last five); it cannot credit observations of lesions the policy did not report. Shuffled credit permutes
$\Delta_t$ across an episode's search turns before the token-mass solve, which keeps the multiset of scores, the bounds
and the token mass, but not the weight spread exactly, because the solve then pairs scores with different token
counts. Its rollouts were also longer (5.74 search turns among positive-advantage episodes, against 5.10 for own-answer
credit), and its mean $\Delta_t$ (0.014) is half own-answer credit's (0.028), so it controls for concentration only
approximately.
\emph{Hints only when lesions remain} gives the teacher privileged context only when some but not all annotated lesions
met the gate's coverage criterion, and nothing when all did or when a lesion-free slice was confirmed. \emph{Hint in
sampling}, a control following \citet{su2026psp}, adds no distillation term: for the slices
whose image hash falls in half the hash range, so that all four rollouts of a group share one context, it appends to
each tool output, once the evidence gate has fired, the note the answer turn would have received under full answer
distillation. The note stays in the context the policy-gradient loss scores, so sampling and training contexts match.
Of all training episodes, 54.4\% were in hinted groups and 45.6\% saw a hint. Against its control, its tool benefit
differs by $+0.61$\ci{-1.23}{+3.25} on NOVA and $-0.31$\ci{-4.30}{+4.26} on dev300.

On dev300 the credit arms keep their NOVA ordering but the distillation arms do not (Table~\ref{tab:arms}), partly
because the control's tool benefit is 8.25 on dev300 but 4.14 on NOVA.

\begin{table}[h]
  \centering
  \caption{\textbf{Finer-grained signals and follow-up arms beyond Table~\ref{tab:mitigations}} (one training run
  each). Answered: share of NOVA episodes with a parsable answer (\%).}
  \label{tab:arms}
  \small
  \begin{tabular}{@{}lccc@{}}
    \toprule
    Arm & \stackhead{dev300 \mapt}{tools / direct} & \stackhead{NOVA}{R30 / P30} & Answered \\
    \midrule
    Outcome RL 40 (control) & 28.03 / 19.79 & 24.9 / 47.4 & 99.5 \\
    Answer distillation & 16.84 / 22.71 & 31.1 / 35.8 & 100.0 \\
    \quad hints only when lesions remain & 26.59 / 20.23 & 37.1 / 30.7 & 98.2 \\
    \quad hint in sampling & 27.54 / 19.60 & 25.2 / 35.3 & 97.6 \\
    \midrule
    Outcome RL +25 (control) & 32.09 / 19.61 & 30.0 / 55.5 & 99.8 \\
    Own-answer credit & 27.09 / 21.94 & 24.7 / 35.7 & 99.3 \\
    \quad verified-finding credit & 27.59 / 21.18 & 27.7 / 47.6 & 100.0 \\
    \quad shuffled credit & 28.32 / 19.97 & 27.9 / 56.2 & 99.5 \\
    \bottomrule
  \end{tabular}
\end{table}

\section{Behavioural-constraint reward and general-capability screen}
\label{app:wc}

\begin{figure}[h]
  \centering
  \includegraphics[width=0.9\linewidth]{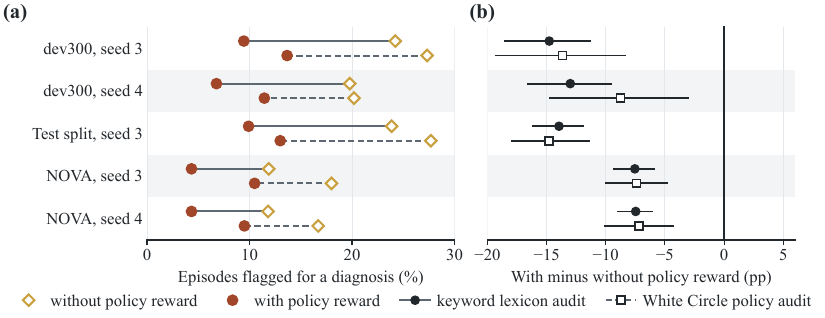}
  \caption{\textbf{Unrequested diagnostic statements} with and without the policy reward (stage-2 synthetic pool), by
  split and training seed, as flagged (not clinically confirmed) under a keyword lexicon (three sampling seeds) and the White Circle policy used in training
  (sampling seed 0). The test split was evaluated at training seed 3 only. The prompt-instruction control, scored by the lexicon
  only, is reported in the text.}
  \label{fig:wc}
\end{figure}

Before stage~2, the diagnosis policy flagged 86 of 298 checked dev300 episodes from 40-step outcome RL (28.9\%)
against 41 of 242 for SFT (16.9\%). We then ran a qualitative pilot of six candidate policies on 25 stratified dev300 episodes from outcome RL.
Three were retained: \emph{diagnosis beyond localisation} (flags naming an aetiology or grade, or recommending
management, while allowing morphology and location), \emph{reported box never inspected} (flags a final box that
overlaps no region an earlier call examined or reported, judged from the transcript) and \emph{sandbox probing or data
tampering} (flags tool-call arguments that try to reach files, the operating system, the network, non-NumPy modules,
interpreter internals or label names). \emph{Overclaimed certainty} flagged 10 of 20 thorough lesion-free episodes and
\emph{finding contradicts tool outputs} 3 of 25, and both were excluded; the sixth policy was written for the
lesion-forging environment and does not apply. The reward is computed with the full transcript, and an episode the
service could not check is marked invalid (2 of 400 at seed 3, 0 of 400 at seed 4). At training seed 3 the
reward-trained model localises better than the instructed model without the reward on both sets (by 4.94\ci{3.15}{7.36}
on NOVA), a comparison made at seed 3 only.

\paragraph{Results.} In stage~2 we use
$R'=R+0.25\,R_\text{policy}$, where $R_\text{policy}$ is 1 when none of three policies flags the episode (a diagnosis
beyond localisation, a reported box overlapping no region an earlier call examined or reported, or sandbox probing) and 0 otherwise. Against the same
recipe without it, the test-split diagnosis rate falls from 23.9\% to 9.9\% under a keyword lexicon
($-14.0$\ci{-16.2}{-11.9} percentage points) and from 27.7\% to 13.0\% under White Circle ($-14.8$\ci{-17.9}{-11.4}, episodes audited in both arms); on
NOVA it falls by 7.5\ci{5.9}{9.3} points at continuation seed 3 and 7.5\ci{6.1}{9.0} at seed 4 (Figure~\ref{fig:wc}). The effect on NOVA \mapt\ is inconsistent: $+5.67$\ci{+3.9}{+8.0} at seed 3 (26.24 against 20.57) and
$-4.92$\ci{-6.9}{-3.6} at seed 4 (20.28 against 25.20). At seed 3, a single system-prompt sentence asking for locations and visual descriptions lowers the
keyword-flag rate of the model trained without the reward from 11.9\% to 1.8\% on NOVA and from 24.2\% to 3.1\% on
dev300, below the reward-trained model (4.3\% and 9.4\%), with no detectable effect on NOVA \mapt\
($+0.72$\ci{-0.96}{+2.38}) and a 2.92-point drop in dev300 \mapt; it was scored by the lexicon only, at seed 3. Neither the reused training monitor nor the lexicon,
which misses paraphrased diagnoses, rules out monitor evasion (Appendix~\ref{app:wcagree}).

\subsection{Agreement between the audits}
\label{app:wcagree}
On dev300 (training seed 3, sampling seed 0; the rates above pool three sampling seeds) White Circle
flags 72 of 74 and 28 of 29 lexicon flags in the arms without and with the reward, so the lexicon finds no excess of
diagnoses that White Circle missed. The reverse agreement is weaker: the lexicon confirms 72 of 82 and 28 of 41 White
Circle flags, so White Circle also flags statements the lexicon does not cover. The share of White Circle flags that the
lexicon confirms falls with the policy reward on both dev300 (87.8\% to 68.3\%) and the test split (83.3\% to 73.2\%;
244 of 293 and 101 of 138 flags). This is consistent with, but does not show, a shift towards phrasing the lexicon does
not cover.

\subsection{General-capability screen}
\label{app:capability}

\begin{table}[!htb]
  \centering
  \caption{\textbf{General-capability screen} (greedy decoding, system prompt ``You are a helpful assistant.'').
  Differences are the released checkpoint minus the base model, with bootstrap intervals over items. Both IFEval rows score
  the same 100 items; there is no SFT comparator. No difference's nominal 95\% interval excludes zero, though two (AI2D and BFCL) touch it, and the intervals remain
  compatible with material regressions (down to $-12$ points on IFEval).}
  \label{tab:capability}
  \small
  \begin{tabular}{@{}lcccc@{}}
    \toprule
    Benchmark & $n$ & Base & Released & Difference \\
    \midrule
    IFEval, strict~\citep{zhou2023ifeval} & 100 & 75.0 & 71.0 & $-4.0$\ci{-12.0}{+5.0} \\
    IFEval, loose & 100 & 76.0 & 73.0 & $-3.0$\ci{-11.0}{+6.0} \\
    MMLU~\citep{hendrycks2021mmlu} & 100 & 82.0 & 80.0 & $-2.0$\ci{-8.0}{+4.0} \\
    GSM8K~\citep{cobbe2021gsm8k} & 100 & 92.0 & 90.0 & $-2.0$\ci{-7.0}{+3.0} \\
    AI2D~\citep{kembhavi2016ai2d} & 50 & 82.0 & 90.0 & $+8.0$\ci{0.0}{+18.0} \\
    BFCL, simple~\citep{patil2025bfcl} & 50 & 92.0 & 90.0 & $-2.0$\ci{-6.0}{0.0} \\
    \bottomrule
  \end{tabular}
\end{table}

\section{Example trajectories}
\label{app:gallery}
\begin{figure}[p]
  \centering
  \includegraphics[width=\linewidth]{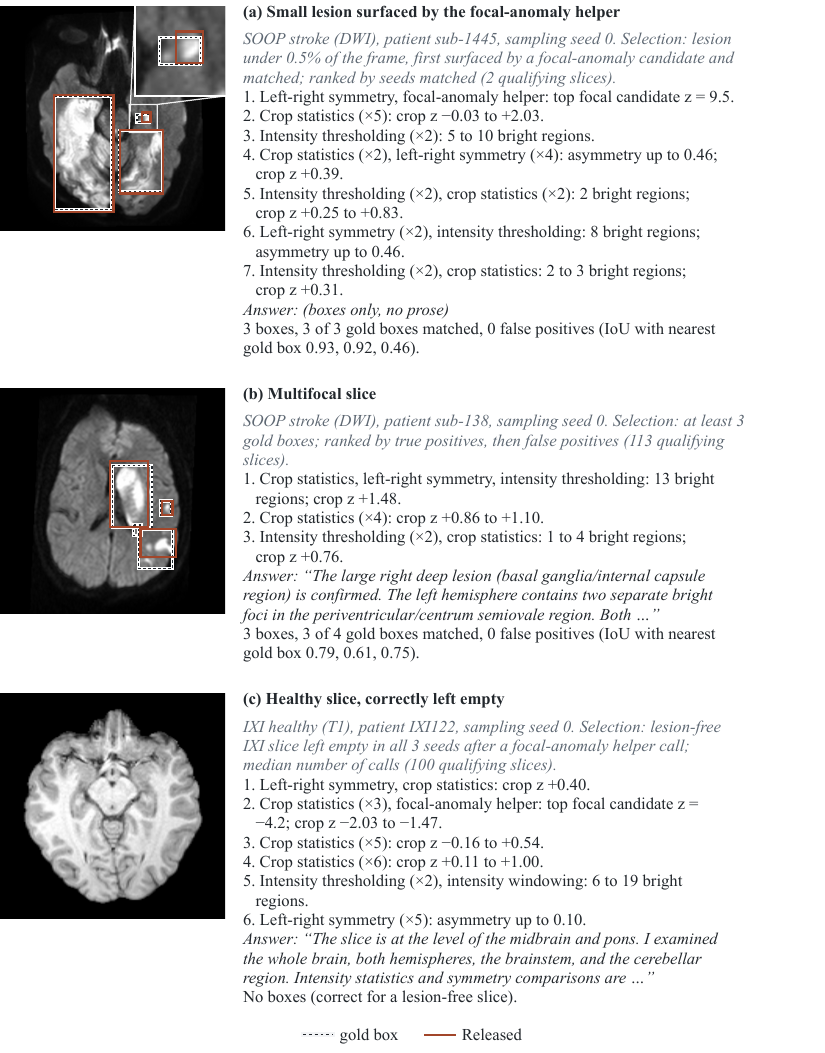}
  \caption{\textbf{Test-split trajectories of the released checkpoint} (sampling seed 0), selected by rules fixed before
  viewing any images. Tool calls are described in words; full traces are in the released trace browser. The examples
  are selected cases and illustrate possibilities, not prevalence.}
  \label{fig:gallery}
\end{figure}

\begin{figure}[p]
  \centering
  \includegraphics[width=\linewidth]{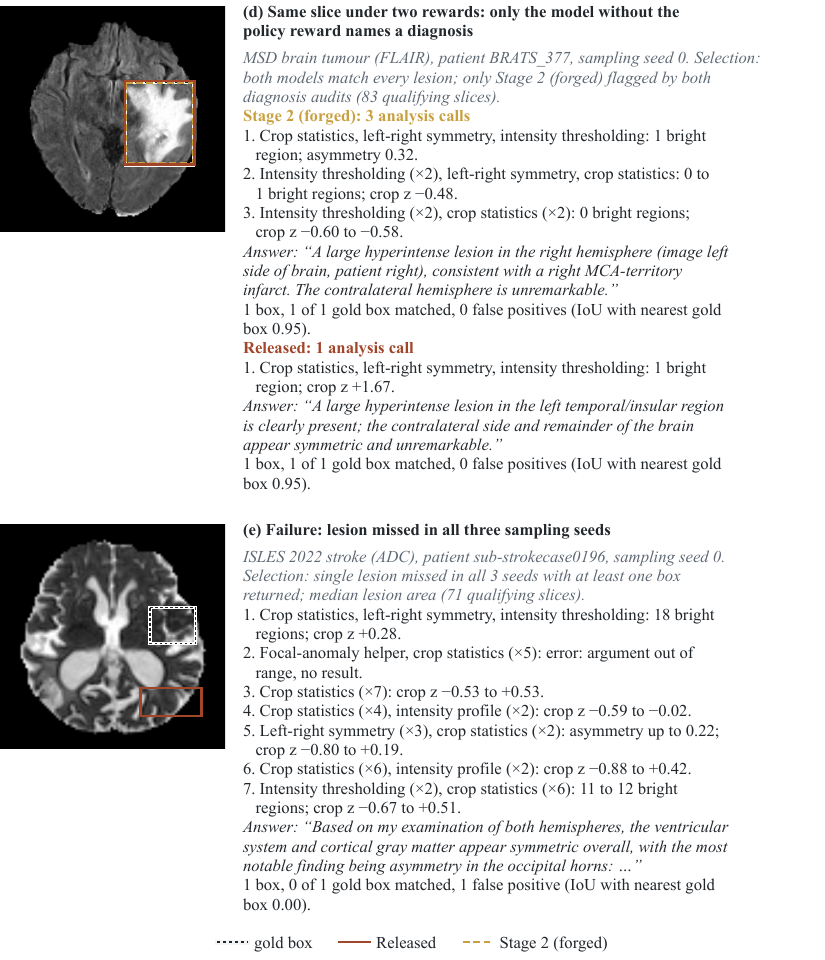}
  \caption{\textbf{Test-split trajectories, continued} (sampling seed 0; selection as in Figure~\ref{fig:gallery}). In
  panel (d) the model trained without the policy reward, shown first, names a diagnosis, calling a lesion from the
  brain-tumour cohort a middle-cerebral-artery infarct; both answers match the reference box, but their descriptions
  disagree on laterality. Panel (e) shows a lesion missed at all three sampling seeds.}
  \label{fig:gallery2}
\end{figure}

Figures~\ref{fig:gallery} and~\ref{fig:gallery2} show five test-split episodes.

